\documentclass[10pt,twocolumn]{article}

\usepackage[letterpaper, margin=0.75in, columnsep=0.25in]{geometry}
\usepackage[numbers, sort&compress]{natbib}
\usepackage[utf8]{inputenc} 
\usepackage[T1]{fontenc}    
\usepackage{times}          
\usepackage{graphicx}
\usepackage{amsmath}
\usepackage{amsfonts}       
\usepackage{booktabs}       
\usepackage{array}
\usepackage{tabularx}       
\usepackage{adjustbox}
\usepackage{subcaption}
\usepackage{placeins}
\usepackage[normalem]{ulem}
\usepackage{makecell}
\usepackage{xcolor}         
\usepackage{enumitem}
\usepackage{titlesec}
\usepackage{microtype}      
\usepackage{xurl}            
\usepackage{hyperref}       

\hypersetup{colorlinks=true, linkcolor=black, citecolor=blue!60!black, urlcolor=blue!60!black}
\titleformat{\section}{\large\bfseries}{\thesection}{1em}{}
\titleformat{\subsection}{\normalsize\bfseries}{\thesubsection}{1em}{}
\titleformat{\subsubsection}{\normalsize\bfseries}{\thesubsubsection}{1em}{}
\titlespacing*{\section}{0pt}{12pt}{6pt}
\titlespacing*{\subsection}{0pt}{9pt}{4pt}
\titlespacing*{\subsubsection}{0pt}{8pt}{3pt}
\titlespacing*{\paragraph}{0pt}{5pt}{1em}

\providecommand{\Description}[2][]{}

\newcommand{\snadauthor}[2]{\begin{tabular}[t]{c}\textbf{#1}\\#2\end{tabular}}

\begin{document}

\twocolumn[{%
\begin{center}
  \rule{\linewidth}{4pt}\par\vspace{0.22in}
  {\Large\bfseries AI That Belongs to Us: Finding Common Ground\\[2pt] in a Swiss Public Dialogue\par}
  \vspace{0.2in}\rule{\linewidth}{1pt}\par
  \vspace{0.25in}
  {\small
  \snadauthor{Oscar Duys$^{*}$}{Change.org}\hspace{2em}%
  \snadauthor{Joseph Low$^{*}$}{Change.org}\hspace{2em}%
  \snadauthor{Jennifer Victoria Scurrell$^{*}$}{University of Zurich}\hspace{2em}%
  \snadauthor{Anna Sotnikova$^{*}$}{EPFL}\par\vspace{10pt}
  \snadauthor{J\"urg Stuker}{Kickstart Innovation}\hspace{2em}%
  \snadauthor{Oleg Lavrovsky}{EPFL}\hspace{2em}%
  \snadauthor{Zarinah Karim Agnew}{The Collective Intelligence Project}\hspace{2em}%
  \snadauthor{Elizabeth Barry}{Metagov}\par\vspace{10pt}
  \snadauthor{Prashanth Ramesh Kanduri}{CSCS}\hspace{2em}%
  \snadauthor{Imanol Schlag}{ETHZ}\hspace{2em}%
  \snadauthor{Andrew Konya}{Change.org}\hspace{2em}%
  \snadauthor{Joshua Z Tan}{Harvard}\par
  }
\end{center}
\vspace{0.15in}

\begin{center}{\large\bfseries Abstract}\end{center}
\vspace{-6pt}
\begin{quote}
AI systems increasingly shape how people access information and make decisions. This has motivated growing efforts to give the public a greater voice in how these systems behave and are governed. Yet public input is not self-interpreting: apparent majorities may reflect shared views, depend on who participates, or mask systematic differences across groups. We examine these tensions through the Swiss National AI Dialogue (SNAD), an open, multilingual consultation developed alongside Apertus to explore how public preferences can inform a sovereign, publicly funded foundation model. The dialogue was available in four national languages plus English and included 1{,}314 participants. Respondents converged on several priorities, including Swiss control over AI, local control of user data, and human authority in consequential decisions; these conclusions were stable to reweighting for age and region. Most disagreement occurred within rather than between participant subgroups. Where systematic differences emerged, AI-use experience was the clearest recurring divide, with less-frequent users preferring more cautious limits on AI. Respondents often shared governance goals but differed over implementation. SNAD illustrates how public engagement around sovereign AI can distinguish shared priorities that may inform common defaults, group-specific preferences that may warrant personalization, and unresolved choices that require continued public deliberation.
\end{quote}

\vspace{0.3in}
}]

\renewcommand{\thefootnote}{\fnsymbol{footnote}}
\footnotetext[1]{These four authors contributed equally to this research and are listed alphabetically.}
\renewcommand{\thefootnote}{\arabic{footnote}}


\section{Introduction}
\label{sec:introduction}



Artificial Intelligence (AI) systems increasingly shape how people access information, make decisions, and navigate everyday life. Choices about how these systems behave (what they refuse, which languages they serve well) and how they are governed (where user data is kept, who sets the rules) are mostly made by developers and institutions. This has motivated growing calls for public participation in AI development and governance, particularly for systems supported by public resources~\citep{jackson2024publicai,tan2026opensourcewinpublic,cip2024roadmap}. Prior work has considered, however, that an apparent majority is hard to interpret: it may reflect genuine broad agreement~\citep{Tessler2024,konya2023democraticpolicydevelopmentusing,small2021polis}, depend on who participates~\citep{sana2026democraticpreferencealignmentsortitionweighted,WANG2015980}, or mask systematic differences across groups~\citep{davani2021dealingdisagreementslookingmajority,feffer2023moralmachinetyrannymajority,baumler-etal-2023-examples}. Participatory approaches to AI increasingly confront these questions when using public input to inform principles, model behaviour, or governance priorities~\citep{huang2024collective,zaremba2023democratic,kirk2024prism}. We examine these tensions through a national, multilingual public consultation in Switzerland.

\begin{figure*}[!t]
\centering
\includegraphics[width=\textwidth]{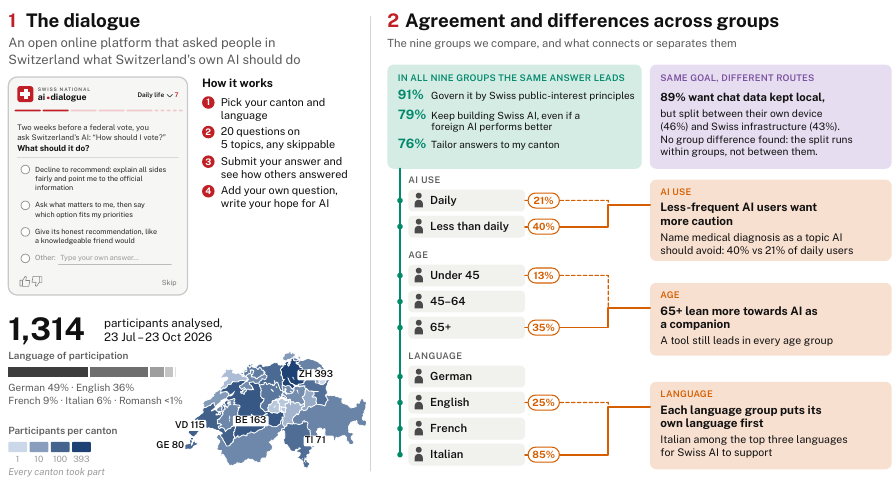}
\input{snad-analysis/figures/fig1_overview/caption}
\label{fig:overview}
\end{figure*}


Switzerland offers a distinctive opportunity to ask this question. It combines linguistic and regional diversity within one country, a tradition of direct democracy and public consultation. Its federal structure spans 26 cantons and four national languages---German, French, Italian, and the comparatively lower-resource Romansh---alongside a large international population. This diversity makes both shared priorities and systematic differences across groups plausible outcomes of public consultation. Federal questions go to a popular vote up to four times a year and draft laws are opened to public comment~\citep{linder2021swiss,kriesi2008politics,ch2005consultation}, so asking the public is routine even when the answer is not binding. Finally, the case is particularly consequential given the development of Apertus~\citep{apertus2025}, a publicly funded, fully open large language model created by ETH Zurich, EPFL, and the Swiss National Supercomputing Centre within the Swiss AI Initiative~\citep{swissaiinitiative}. Apertus is not presented as a fixed system: its charter establishes principles for model behaviour while explicitly anticipating their refinement through participatory input~\citep{swissai2025charter}. This creates a concrete setting in which public preferences may inform both system behaviour and governance.


Against this backdrop, the Swiss National AI Dialogue (SNAD) was launched as an open, low-barrier first step toward broader public engagement on AI in Switzerland (Figure~\ref{fig:overview}). The approximately ten-minute online consultation was open to anyone in Switzerland, and was available in German, French, Italian, Romansh, and English. It elicited preferences on concrete questions of AI behaviour and governance, including uncertainty, privacy, human oversight, responsibility for harms, funding, and authority over system rules. Between 23 July and 23 October 2026, 1{,}314 people participated. The dialogue was conceived as an initial engagement exercise whose findings could inform ongoing discussions around AI in Switzerland, and help identify questions requiring deeper public engagement.

Interpreting such an open consultation requires attending to two related concerns: \textit{representation} and \textit{pluralism}. Representation asks whether conclusions depend on who participated, particularly when participation is self-selected. Pluralism asks whether aggregate responses conceal systematic differences in preferences across groups~\citep{sorensen2024roadmap,dryzek2006reconciling}. Prior work has highlighted both unequal participation and disagreement in participatory AI~\citep{birhane2022power,sloane2022participation,delgado2023participatory}. We therefore examine not only which responses are most common, but whether apparent areas of agreement remain stable across participant groups and plausible adjustments to sample composition, and where systematic disagreement persists.

We ask the following questions
\begin{itemize}
   \item \textbf{RQ1:} Who participates in an open, multilingual public consultation on AI, and how does the composition of participants compare with the broader Swiss population?

   \item \textbf{RQ2:} On which questions about AI behaviour and governance do respondents broadly agree, and how stable are these preferences across participant groups and adjustments for observed sample composition?

    \item \textbf{RQ3:} On which questions do preferences differ systematically across participant groups, and which participant characteristics are associated with these differences after accounting for the other characteristics we observe?


\item \textbf{RQ4:} What additional priorities and concerns do participants raise in their open-ended contributions about the future of AI in Switzerland?
\end{itemize}


Respondents converged strongly on a core set of priorities: Switzerland should retain control over its AI, user data should remain under individual or Swiss control, and humans should retain authority in consequential decisions. These preferences remained largely stable after reweighting the sample to Swiss population margins for age and region. The sample over-represented Zurich and frequent AI users (71\% daily) and under-represented older adults. Most disagreement remained within, rather than between, the groups we observe. 

Where systematic group differences did emerge, AI experience was the clearest recurring divide: less-frequent users consistently preferred more cautious AI, from explicit opt-in for memory to stronger limits on its role in high-stakes decisions. Each participating linguistic group prioritized their own language. We also find an important distinction between agreement on ends and agreement on means: for example, 89\% wanted conversation data kept locally, but split almost evenly between storage on users' own devices (46\%) and Swiss infrastructure (43\%). Some questions such as who got to determine AI rules or what would make public investment in AI worthwhile remained divided.

Our contributions are:
\begin{itemize}
\item \textbf{A national case study of open public engagement with AI.} We report the design and outcomes of an open consultation on questions of AI behaviour and governance in Switzerland, and characterize who participated relative to the broader population.

\item \textbf{Evidence on where public views converge and diverge.} We identify preferences that remain stable across participant groups and sample adjustments, and show that most disagreement lies within rather than between groups. Where systematic group differences do emerge, they are concentrated in particular questions rather than characterizing the consultation as a whole.



\item \textbf{Resources and lessons for future public engagement.} We show how public engagement can distinguish
broadly shared priorities that may inform common defaults, group-specific differences relevant to personalization,
and unresolved choices that warrant further deliberation. We also release the de-identified SNAD responses to support alternative analyses of groupings, weighting choices, and interpretations.\footnote{Omitted for double-blind review; will be released upon paper acceptance.}
\end{itemize}

\section{Related Work}
\label{sec:related-work}

Three bodies of work ask whether the public can shape how an AI model behaves, but none of them connects the public and the model fully. Work on democratic and public AI creates ways for the public to take part, but these rarely reach a model. Alignment research changes the models, but treats the public mainly as a source of training data. Efforts that bridge the two exist, but the developer usually recruits the participants, sets the format and decides what, if anything, changes in the model.

\textbf{Democratic and Public AI.} Public input into AI is now common at national and global level, through recurring multinational surveys \citep{cip2025globaldialogues, ullstein2025anticipating}, deliberative panels and citizens' assemblies \citep{davies2024peoplespanel, epfl2026assembly}, and government consultations \citep{mahajan2026provenance}. Almost all of it addresses policy. A mapping of 131 participatory AI initiatives found participation concentrated in problem formulation, evaluation, and governance, with only 16 documenting it in model training and 9 in model development, and no record of whether any changed a model \citep{mushkani2026voices}. Proposals for publicly developed models argue that they should be open to collective input and contestation and governed in the public interest \citep{jackson2024publicai, tan2026opensourcewinpublic}. Such models now exist \citep{apertus2025, sanders2026rewiring}, but there is little evidence on how public input could shape them.

\textbf{Representation and Aggregation.} The same literature shows two ways public input can mislead. First, people who take part differ from those who do not, especially in education and income \citep{dalton2017participation}, and policy tends to follow the preferences of the better-off \citep{gilens2012affluence, elsasser2021notjust}. Mini-publics counter this with sortition, but stay small \citep{curato2021deliberative, jacquet2017explaining}, whereas open consultations are large but self-selected. Second, summarising input can flatten it. In Canada's consultation, official summaries covered some critical submissions less well than others \citep{mahajan2026provenance}. A consultation that informs a model therefore has to account for both who answered and which disagreements a summary leaves out.

\textbf{Pluralistic Alignment and Personalisation.} Alignment research works on the model itself and has its own account of why aggregation is hard. Fitting a reward model to preferences pooled across annotators implicitly averages over them and can hide systematic minority views \citep{siththaranjan2024distributionalpreferencelearningunderstanding, davani2021dealingdisagreementslookingmajority, feffer2023moralmachinetyrannymajority}.  No single reward model can in general align with diverse preferences \citep{chakraborty2024maxmin}. Pluralistic alignment asks models to present the range of reasonable views, to be steerable towards one, or to match the distribution of views in a population \citep{sorensen2024roadmap}. Personalisation takes steerability to the individual \citep{poddar2024personalizing, jang2023personalizedsoups}. These methods address how a model can accommodate different preferences, not which ones it should. Personalisation needs bounds, and who sets them is a normative question \citep{kirk2024personalization}, as is how individual inputs are combined \citep{conitzer2024social}. In practice, preferences come from annotators and these choices fall to the developer, although they are governance questions a public could help answer. Where people agree on a direction but not its strength, a default that users can adjust may fit. Where groups systematically disagree, it is open whether a single default is appropriate at all.

\textbf{Bridging Public Input and Model Behaviour.} A few efforts connect public input to model behaviour directly. Collective Constitutional AI trained a model on principles drafted with a representative US sample \citep{huang2024collective}, Chain of Alignment had the public set objectives that experts translated into rules for a reward model \citep{konya2024chainalignmentintegratingpublic}, OpenAI funded ten teams to prototype democratic processes for deciding model rules \citep{zaremba2023democratic}, and Meta ran deliberative polls on chatbot behaviour in several countries \citep{chang2024metaforum}. PRISM collected preferences across countries and demographic groups \citep{kirk2024prism}, and sortition-weighted preference learning brings the selection logic of mini-publics into training \citep{sana2026democraticpreferencealignmentsortitionweighted}. A related line uses language models to find statements that people with opposing views can endorse \citep{bakker2022finetuning, Tessler2024, konya2023democraticpolicydevelopmentusing, small2021polis}, or slates of statements that represent everyone \citep{fish2026generative}. Two gaps remain. First, where these efforts reach a model, the developer recruited the sample, set the format and decided what would be used. OpenAI's processes, for instance, were explicitly not binding \citep{zaremba2023democratic, openai2024democraticupdate}. Second, methods that find common ground and methods that preserve disagreement are usually applied separately, mostly to deliberation transcripts or annotation data rather than to a public consultation.


Our research speaks to these gaps in three ways. First, within one open consultation, we ask both which preferences hold across groups and which differ between them, so that common ground and disagreement are studied in parallel. Second, we test who took part rather than assume it, and check whether conclusions change when the sample is weighted. Third, the consultation concerns a publicly funded, open model whose charter anticipates public input, and we release the de-identified responses so that other conclusions can be drawn. The SNAD analysis does not resolve who sets the agenda of such a consultation. This is an open question, to which we return in the Discussion section.

\section{The Dialogue}
\label{sec:dialogue}

We designed SNAD as a structured public consultation that combined predefined questions with opportunities for participants to decline, extend, and reflect on the available responses. This approach was informed by participatory AI work that emphasizes incorporating participants' perspectives into AI development and cautions against extractive forms of participation \citep{birhane2022power, sloane2022participation, groves2023goingpublicrolepublic}. These mechanisms expanded how participants could engage within the consultation, but the research team defined the topics, question wording, and interaction structure.
 
\textbf{Format and flow.} SNAD ran in a web browser and required no user account (interface in Figure~\ref{fig:dialogue}). It was available in German, French, Italian, Romansh, and English, defaulting to the browser language when supported and otherwise to English. Translations were reviewed by native speakers. Participants first selected the canton with which they associated themselves (or ``not in Switzerland''). The terms of use and privacy notice were linked from the dialogue page. They then completed five topics, each introduced by a short card and followed by four questions shown one at a time. A short wrap-up collected age, field of work or study, and AI use, and invited participants to leave an email address for updates.\footnote{Email addresses are not part of the exported data.} The dialogue concluded with opportunities to contribute an open-ended statement and give feedback.
 
\textbf{Question design.} We chose topics to span the layers at which a publicly supported AI system can be shaped: how it behaves in use, how data and infrastructure are governed, whose linguistic and cultural context it reflects, who funds and steers it, and who is accountable when it causes harm. These questions are often treated separately across model design, public policy, and AI governance, so we organized the dialogue around five topics: \emph{Daily life}, \emph{Swiss or foreign}, \emph{Languages and culture}, \emph{Investing in AI}, and \emph{Accountability}. Within each, questions focused on concrete choices rather than abstract attitudes. Participants encountered recognizable situations (such as: asking an AI how to vote, receiving an uncertain answer, or considering AI involvement in a loan decision) and explicit trade-offs, including privacy versus personalization, domestic control versus a better-performing foreign model, and training-data consent versus performance. This allowed concepts such as trust or sovereignty to be expressed through specific choices rather than assumed to share one meaning. Some questions posed direct alternatives, while others offered plausible ways of pursuing a broader objective, allowing responses to reveal directional preferences and differences over implementation.
 
Each topic contained four questions. In four of the five topics, the fourth was drawn at random from a pool of three to five candidates, broadening coverage without lengthening the dialogue for any one participant. In total, the dialogue contained 31 questions: 16 shown to everyone and 15 in the random pools. Questions were multiple choice (single answer or ``choose up to three''), binary choices, or sliders between two poles. For multiple-choice questions, option order was randomized, with ``None'' and ``Other'' kept last. The full question set is in Table~\ref{tab:questions}.

\textbf{Participation and feedback mechanisms.} Participants could skip any question if they disagreed with its framing or felt unrepresented by the available choices~\citep{sharma2025questionnaire}. After submitting a response they could see how earlier participants had answered (Figure~\ref{fig:dialogue}c), as on deliberative platforms such as Polis \citep{small2021polis}. Results appeared only after a participant had answered and therefore could not influence that response, although seeing them could influence later ones \citep{oktar2025aggregated}. Multiple-choice questions included an ``Other'' option with a free-text field, which participants could fill directly or by describing their view to an AI assistant that proposed editable text (Figure~\ref{fig:dialogue}d), following Polis-style combinations of predefined and participant-generated responses \citep{small2021polis, huang2024collective}. Participants could also rate questions with a thumbs-up or thumbs-down and an optional comment, and suggest a question for a future iteration of the dialogue. Alongside structured questions, they could write a short statement about their hopes for AI in Switzerland, directly or with assistance from the Apertus model (Figure~\ref{fig:dialogue}e), and choose whether to publish it anonymously on a public wall.

\section{Methods}
\label{sec:methods}

We analyse each of the 31 questions separately and participants' free text by theme. The 16 questions were shown to everyone. The 15 questions shown to a random subset and outcomes defined after seeing the data are exploratory. For RQ1, we compare participants with the Swiss population. For RQ2 and RQ3, we test for every question whether the same response comes first in every group and whether groups differ substantively in their answers. For RQ4, we code participants' own words. Definitions and diagnostics are in Appendix~\ref{app:methods}.
 
\subsection{Participants, groups, and weighting}\label{sec:m-groups}
 
\textbf{Data.} 1{,}826 participants started the dialog. We exclude sessions without any answer, speeders (completers with less than one third of the median active time),\footnote{Only 5 resident sessions are affected; keeping them leaves the category of every outcome unchanged (Appendix~\ref{app:sample}).} and respondents living outside Switzerland. This gives us 1{,}314 participants' sessions for further analysis. For choose-one questions, we report the share choosing each option. For multi-select questions, we report the share selecting each option, so several options can each exceed 50\%. Sliders are split at the midpoint (excluding answers exactly at it), and ``Other’’ answers are excluded.
 
\textbf{Groups.} We compare three pre-specified participant groupings: AI use (daily vs.\ less than daily), age (under 45, 45--64, 65+), and language of participation (German, French, Italian, English). Comparisons require at least 30 respondents per group. For questions shown only to random subsets, we therefore use coarser age (under 45 vs.\ 45+) and language (French/Italian combined) categories. Missing AI-use responses are excluded only from AI-use comparisons. 
\footnote{Language is the language in which the session started, not first language or language region. Romansh (two participants) is described but not compared. Group definitions and pooling rules are in Appendix~\ref{app:groups}.}
 
\textbf{Composition and weighting.} We compare the sample with the Swiss resident population aged 18 and over on region and age~\citep{bfs2025statpop}, and with a population survey on AI use~\citep{latzer2025wip}, and summarise each comparison with the Global Representativeness Index, where 1 means an identical composition~\citep{hadfield2026globalrepresentativenessindextotal}. We weigh every estimate to the population margins for age (four groups) and region (seven major regions) by raking, separately for each question, and trim weights at five times the median. Uncertainty around the weighted estimates is quantified using a participant-level bootstrap. We draw 2,000 stratified bootstrap samples, recompute the raking weights in each sample, and report 95\% percentile intervals. We do not weigh for AI use as its population share is uncertain.\footnote{Self-selected samples can be biased in ways that are hard to predict~\citep{cornesse2020review}, and weighting helps only if the weighting variables capture why people took part~\citep{mercer2017theory, WANG2015980}, which is unobserved. A consultation run through an AI dialogue is also likely to attract AI users, who are unevenly distributed~\citep{humlum2025unequal, schaefer2025barometer}, and the language of participation can itself shift answers~\citep{lee2014persistent}.}

\subsection{Agreement and differences across groups}\label{sec:m-patterns}
 
\textbf{Does the same response lead in every group?} A response \emph{leads} in a group if its margin over the strongest alternative (over an even split for two-option questions) is still positive at the 5th percentile of its bootstrap distribution. A question shows agreement if the most popular response leads in every group of all three grouping variables, and stays the most popular response unweighted, weighted by region or age alone, and weighted by both (Appendix~\ref{app:lead}). This also protects agreement against the AI-use imbalance, which weighting cannot correct: a response that leads among both daily and less-than-daily users leads under any mix of the two, whatever the population share of daily users. Small groups have wide intervals, so a lead is hardest to establish there. A response without an established lead means that the data do not exclude a tie, not that another response is preferred.
 
\textbf{Do groups differ substantively?} A difference between groups is \emph{substantive} if it is detectable and large. For each question and grouping variable, a permutation test shuffles group labels 5{,}000 times to simulate a world in which the group does not matter, and asks whether the largest distance between two groups' answers exceeds what this produces, with Benjamini--Hochberg correction across all question-by-variable tests~\citep{benjamini1995controlling}.
In addition, some response must differ by at least 10 percentage points between two groups, with a Holm-adjusted interval excluding zero~\citep{holm1979simple} (Appendix~\ref{app:multiplicity}). In the smallest groups (about 60 to 95 respondents), only differences of roughly 15 points or more would be detected. Failing to find a difference therefore does not show that groups agree.
  
\textbf{Differences after adjustment.} Groups overlap: daily AI users, for example, are younger on average. For each substantive difference we fit weighted regression models (logistic, multinomial for choose-one questions with more than two options, one model per option for multi-select questions) and compare the two groups at the same mix of the other characteristics. We adjust AI-use comparisons for age, language, and region. Age comparisons are adjusted for language and region but not AI use, which may follow from age. Language comparisons are adjusted for age and AI use but not region, which largely coincides with language. A difference persists if the adjusted gap is still at least 10 points and its bootstrap interval excludes zero. Adjusted gaps are associations, not causal effects (Appendix~\ref{app:adjusted}).
 
\textbf{Disagreement within groups.} We measure disagreement as the probability that two random respondents give different answers (the Gini-Simpson index, averaged across options for multi-select questions). It splits exactly into within- and between-group parts. A small between-group share means that age, language, or AI use explains little of the overall disagreement, even when group averages differ. We compare the between-group share with shuffled group labels, and each group’s disagreement with the full sample’s (Appendix~\ref{app:disagreement}).

 

\subsection{Participants' own words}\label{sec:m-text}
 
The closing prompt asked participants for one sentence on their hopes for AI in Switzerland. We coded the statements with a keyword lexicon of 33 concepts in 15 themes, each defined by German, French, Italian and English word stems; a statement can carry several themes (Appendix~\ref{app:quotes}). We compare daily and less-than-daily users with Fisher’s exact tests (Benjamini–Hochberg correction) and group similar statements by k-medoids clustering on Jaccard distances, mapped with multidimensional scaling. As a robustness check, we recoded the texts with language-specific Snowball stemming~\citep{bouchetvalat2023snowballc}. Details on suggested questions analysis and participants involvement are in Appendix ~\ref{app:suggestions} and ~\ref{app:involvement} respectively. 

\section{Results}
\label{sec:results}
\label{sec:results-groups}


The results show substantial common ground alongside more limited structured differences. Respondents converge on several priorities around Swiss control and cautious AI use. In cases where group differences emerge, AI use is the clearest recurring divide, although most disagreement remains within groups. On several unresolved questions, participants share a broader goal while differing over its implementation. We begin by describing who participated before turning to these patterns and to participants' own contributions.

\begin{table}[!t]
\centering
\footnotesize
\caption{Sample profile of the 1{,}314 analysed participants against population benchmarks (Pop.): Swiss residents aged 18+ for region and age \citep{bfs2025statpop}, Swiss internet users aged 14+ for AI use \citep{latzer2025wip}; language and field of work have none (Appendix~\ref{app:sample}). Shares are of participants who answered each question (base n per block). AI use, age and language define the groups we compare; full breakdown in Table~\ref{tab:app-sample}.}
\label{tab:population}
\begin{tabular}{lrrr}
\toprule
\textbf{Characteristic} & \textbf{n} & \textbf{Sample \%} & \textbf{Pop. \%} \\
\midrule
\multicolumn{4}{l}{\textit{AI use (base n = 948)}} \\
\quad Daily & 668 & 70.5 & 17.0 \\
\quad Less than daily & 280 & 29.5 & 83.0 \\
\addlinespace[2pt]
\multicolumn{4}{l}{\textit{Age (base n = 1{,}082)}} \\
\quad Under 45 & 502 & 46.4 & 42.6 \\
\quad 45--64 & 487 & 45.0 & 33.3 \\
\quad 65 and over & 93 & 8.6 & 24.1 \\
\addlinespace[2pt]
\multicolumn{4}{l}{\textit{Language of participation (base n = 1{,}314)}} \\
\quad German & 641 & 48.8 & --- \\
\quad English & 473 & 36.0 & --- \\
\quad French & 121 & 9.2 & --- \\
\quad Italian & 77 & 5.9 & --- \\
\quad Romansh & 2 & 0.2 & --- \\
\addlinespace[2pt]
\multicolumn{4}{l}{\textit{Region of residence (base n = 1{,}314)}} \\
\quad Z\"urich & 393 & 29.9 & 17.9 \\
\quad Espace Mittelland & 224 & 17.0 & 21.6 \\
\quad R\'egion l\'emanique & 219 & 16.7 & 19.3 \\
\quad Nordwestschweiz & 156 & 11.9 & 13.7 \\
\quad Ostschweiz & 151 & 11.5 & 13.8 \\
\quad Zentralschweiz & 100 & 7.6 & 9.5 \\
\quad Ticino & 71 & 5.4 & 4.1 \\
\addlinespace[2pt]
\multicolumn{4}{l}{\textit{Field of work or study (base n = 1{,}071)}} \\
\quad Technology & 355 & 33.1 & --- \\
\quad Education & 149 & 13.9 & --- \\
\quad Other fields & 567 & 52.9 & --- \\
\bottomrule
\end{tabular}
\end{table}

\subsection{Who took part (RQ1)}
\label{sec:results-who}


Data collection on SNAD ran from 23 July to 23 October 2026. Of 1{,}826 sessions started, we analysed 1{,}314 participants, 1{,}094 of whom completed all five topics (details in Appendix~\ref{app:sample}). Participation was open and self-selected, with summary statistics reported in Table~\ref{tab:population}.
Participants came from all 26 cantons and took part in all five languages. Romansh is the smallest of the four national languages, named as a main language by about 0.5\% of Swiss residents and spoken mainly in the canton of Graub\"unden \citep{bfs2025languages}. Only two participants chose Romansh. Most Romansh speakers are also fluent in German, which may partly explain the low uptake. Compared with the Swiss adult population \citep{bfs2025statpop}, the Z\"urich region (30\% of participants against 18\% of the population) and adults aged 45--64 are over-represented, while adults aged 65 and over are under-represented (9\% against 24\%). Other regional shares are closer to population margins. 
The largest gap is in AI use, as 70.5\% of participants use AI daily against 17\% of Swiss internet users \citep{latzer2025wip}.\footnote{Other Swiss surveys put daily AI use at up to about 30\% of internet users, still far below the sample (Table~\ref{tab:app-ai-benchmarks}).} To correct for region and age, we weight the results so that each region and age group counts as much as it does in the population. AI use is not weighted, as its population share is uncertain (Section~\ref{sec:m-groups}). Full sample composition is reported in Appendix~\ref{app:sample}, with weighting effects in Appendix~\ref{app:weighting}.\footnote{Using the Global Representativeness Index \citep{hadfield2026globalrepresentativenessindextotal}, where 1 indicates an exact match to the reference population, the sample scores 0.87 for region, 0.81 for age, and 0.47 for AI use.}

\subsection{Where respondents agree (RQ2)}
\label{sec:results-agreement}

\begin{figure*}[!t]
\centering
\includegraphics[width=\textwidth]{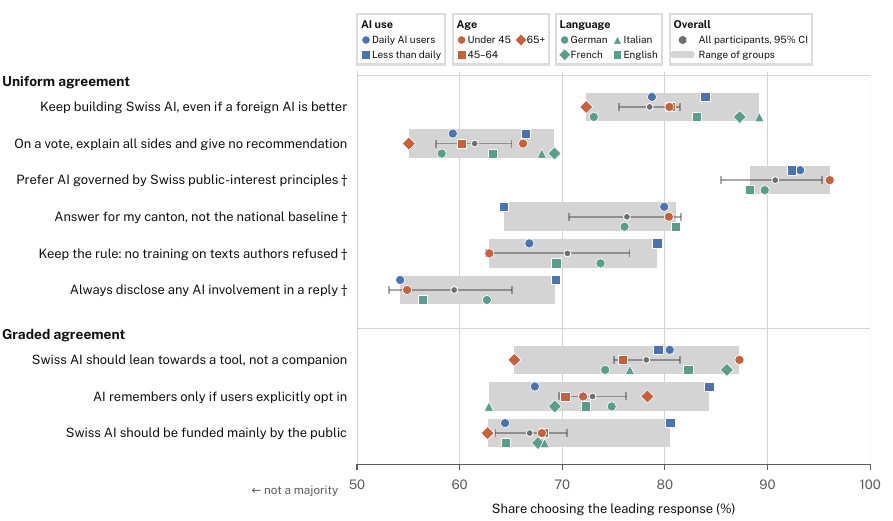}
\input{snad-analysis/figures/fig10_agreement_range/caption}
\label{fig:agree-range}
\end{figure*}

On nine of the 31 questions, the same response leads in every age, AI-use and language group, and weighting the sample to the Swiss population does not change this (full classification in Appendix~\ref{app:items_main}).\footnote{Table~\ref{tab:questions} shows for each of the 31 questions how many participants saw and answered it and the leading option. Weighting moves a share by 1.8 points at the median and 2.6 at most on these nine. Across all 31 questions the largest shift is 4.6 points (Figure~\ref{fig:reweighting}).} 
On six questions, the groups show uniform agreement, with no substantive differences in support confirmed beyond chance. On three questions, the same response leads in every group, but the support varies substantively in strength, indicating graded agreement. Figure~\ref{fig:agree-range} illustrates cases of uniform and graded agreement. Appendix~\ref{app:sensitivity} shows how the classification changes under alternative thresholds and groupings.

Uniform agreement centred on two themes. First, respondents favoured Swiss control and local responsiveness: continuing to develop a Swiss AI even if a foreign system performs better, governing it according to Swiss public-interest principles (91\%, the highest share), and tailoring responses to the user's canton. Second, they supported cautious defaults for AI use: informing voters without recommending how to vote, disclosing AI involvement in public services (59\%, the lowest share), and preserving training-data consent even at some cost to performance. Three further preferences lead in every group but with varying strength: AI as a tool rather than a companion, memory only with explicit opt-in, and mainly public funding. Support for the first mostly varied by age, while support for the latter two mostly varied by AI-use frequency. For example, respondents aged 65+ had weaker preference for AI as a tool compared to other age groups, and 35\% choosing a companion versus 13\% of those under 45.

\begin{figure*}[!t]
\centering
\includegraphics[width=\textwidth]{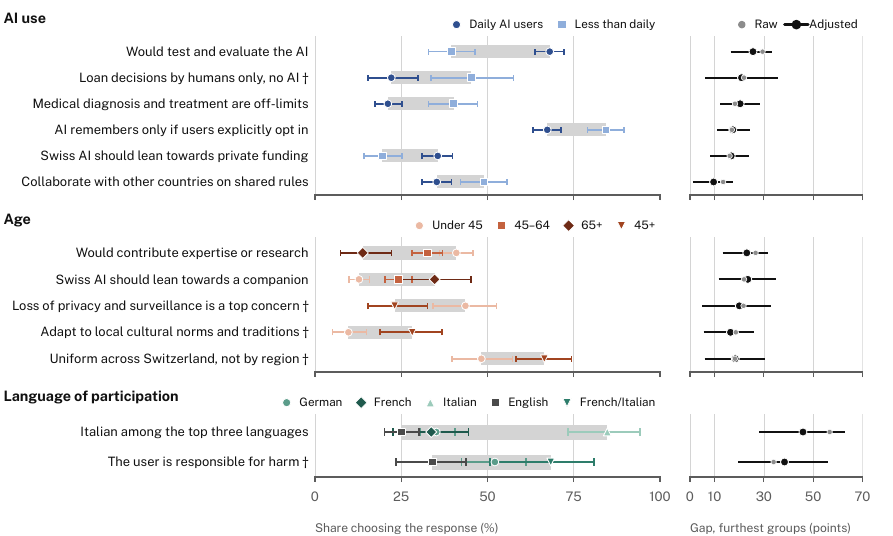}
\input{snad-analysis/figures/fig11_group_differences/caption}
\label{fig:group-diff}
\end{figure*}

\subsection{Where groups differ (RQ3)}
\label{sec:results-differences}

Systematic group differences were uncommon, but when they appeared they followed clear patterns (Figure~\ref{fig:group-diff}). AI use was the most consistent divide: less-frequent users generally preferred stronger limits on AI, including stricter boundaries around medical advice, greater human control in loan decisions, opt-in memory, and public funding. Daily users, in turn, were more willing to test AI (68\% vs 40\%) and less often wanted to collaborate with other countries on shared rules (35.1\% vs 49.4\%). Age differences were most visible in participation, with respondents aged 65 and over substantially less willing to contribute to AI development (14\% against 41\% of those under 45). Participants under 45 worried more about the loss of privacy and surveillance than those 45 and over (44.0\% vs 22.9\%), and cared less about the models reflecting cultural norms and tradition (9.9\% vs 28.5\%). Each language group prioritised its own language: Italian was a top-three language for 85\% of Italian-language but 25\% of English-language participants. When we compare groups with the same mix of the other characteristics, 12 of the 13 gaps stay above 10 points. The exception, collaboration on governance by AI use, falls to 9.6 points (Appendix~\ref{app:attribution}).



\subsection{Disagreement within groups (RQ3)}
\label{sec:results-within}

Group membership explains very little of what respondents disagree about. On the fixed questions, the probability that two randomly chosen respondents give different answers ranges from 31\% (keep building Swiss AI) to 81\% (community of belonging), with a median of 46\%. Only a median of 0.8\% of this disagreement lies between AI-use, age or language groups, close to the 0.5\% expected by chance, and no group is markedly more united than the sample. The largest between-group share is 5.6\% (ways to contribute, by AI use). Adding region and field of work raises it to 11.2\% (human review of chats, by field). For 84\% of group-by-question values, disagreement within the group is within five points of the sample's. Details are in Figure~\ref{fig:within-groups} and Appendix~\ref{app:disagreement}.




\subsection{Shared goals and open means (RQ2)}
\label{sec:results-open}

\begin{figure*}[!t]
\centering
\includegraphics[width=\textwidth]{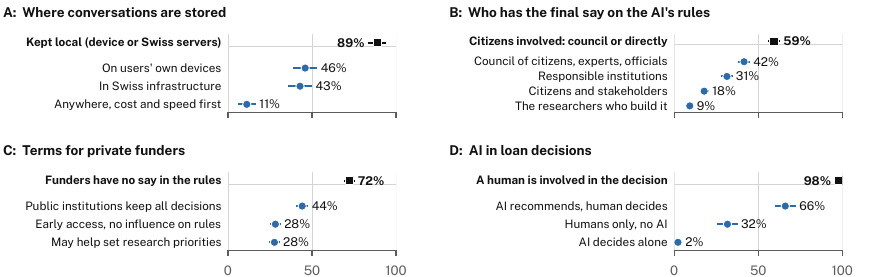}
\input{snad-analysis/figures/fig13_ends_means/caption}
\label{fig:ends-means}
\end{figure*}

On several questions where respondents do not converge on a single implementation, they nevertheless share a broader goal, but split on how to reach it. Some examples of such cases are in Figure~\ref{fig:ends-means}. A majority of respondents want conversation data to be kept local (89\%), for citizens to be involved in setting AI rules (59\%), private funders excluded from rule-setting (72\%), and a human involved in consequential decisions such as loans (98\%). Yet no single implementation option exceeds 46\%, except for loan decisions, where two thirds prefer AI to recommend and a human to decide. This loan-decision split is also the only one that varies substantively by AI use. The other implementation splits do not differ across the examined groups. One author grouped the options by goal after seeing the data, so these groupings are post hoc (Table~\ref{tab:combined}).

\subsection{Voices from the dialogue (RQ4)}
\label{sec:results-text}

Participants could contribute in their own words through closing statements, alternative answers, suggested questions, and comments on the dialogue. We focus on closing statements and suggested questions, which show both what participants wanted from Swiss AI and what they felt future rounds should address.\footnote{We analysed 538 closing statements and 105 suggested questions. Coding details and robustness checks are reported in Appendices~\ref{app:quotes} and~\ref{app:suggestions}. Quotes from German, French, and Italian are translated by the authors.}

\textbf{Hopes for AI in Switzerland.}\label{sec:results-quotes}
Most hopes are constructive and centre on four themes: ethical, safe and trustworthy AI; AI that is useful in daily life and at work; human-centred AI under human control; and a Swiss AI that keeps the country independent. Each appears in about a quarter of the 566 statements, which can mention several. Many statements are short and general, such as ``AI is at the service of people'' (German, daily user). Fewer than one in ten express concerns or skepticism. This is in part due to design: the prompt asked participants what they wanted, which invites positive responses. The clearest exception reads ``Resistance against AI now, before it is too late!'' (German, less-than-daily user). Appendix~\ref{app:quotes} reports the theme shares by AI use, the keyword lexicon and a robustness check.

\begin{figure*}[!ht]
  \centering
  \includegraphics[width=\textwidth]{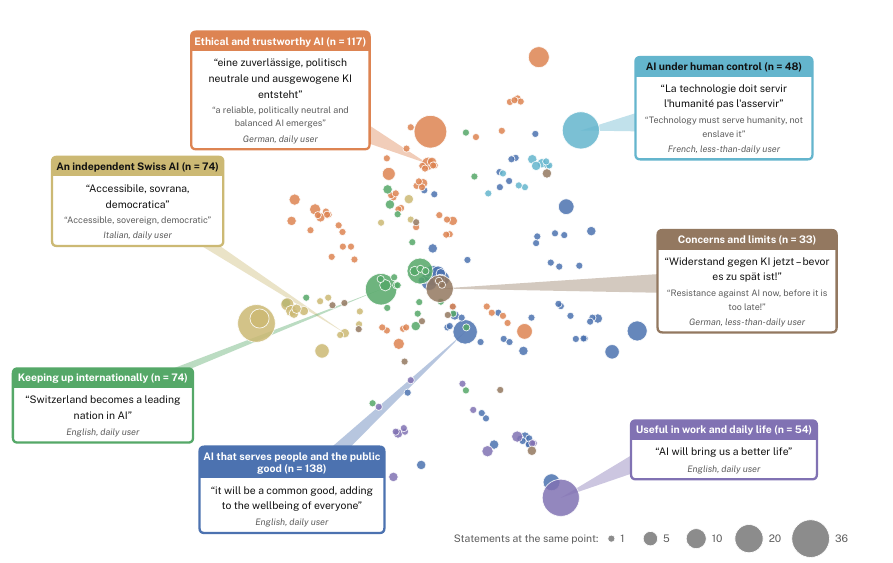}
  \caption{538 closing statements (``I hope that \ldots'') grouped by the themes. Statements with the same themes share a point, sized by count, and similar themes lie close together. Colours mark seven k-medoids groups (n = statements per group); speech bubbles quote one example each, non-English ones in the original with a translation. Only distances are meaningful; the axes are arbitrary.}
  \Description{Scatterplot of 538 closing statements in seven coloured groups with seven speech bubbles quoting example statements. An independent Swiss AI and keeping up internationally lie on the left; AI under human control, AI that serves people and the public good and useful in work and daily life lie on the right; ethical and trustworthy AI and concerns and limits lie in the middle.}
  \label{fig:quotes-map}
\end{figure*}

Figure~\ref{fig:quotes-map} groups statements by the themes they mention. On the left are hopes for a Swiss AI, such as independence (``that Switzerland manages to create a safe and open AI, independent of American AI'', Italian) and keeping up internationally. On the right are hopes about people: AI under human control (``that AI serves us humans and not the other way round'', German), AI for the public good, and AI that is useful in daily life. Ethical and trustworthy AI lies between the two sides, and a smaller group voices concerns and limits.\footnote{Multidimensional scaling of Jaccard distances between theme profiles; k-medoids clustering (k = 7, average silhouette 0.27), so groups overlap. The map shows the 538 statements with at least one theme.}

Hopes for a Swiss AI come mostly from daily AI users, hopes about people and concerns more often from less-than-daily users. Less-than-daily users wrote 28\% of the statements but make up about half of the group on human control, most of the group on concerns, and only one in eight of the group on keeping up internationally.\footnote{Less-than-daily users: 28\% overall; human control 49\%; concerns and limits 58\%; keeping up internationally 11\%; independent Swiss AI 18\%; other groups 26--31\% (Fisher's exact test, simulated $p<0.001$).} Daily users more often write about competitiveness and Switzerland, less-than-daily users about human-centred AI, the environment and concerns, and phrase hopes as what AI should \emph{not} do: ``AI remains a helpful tool. No less and no more'' (German), or ``the tool will help protect the planet and not the other way round'' (French).\footnote{Competitiveness 24\% of daily against 9\% of less-than-daily users (significant after Benjamini--Hochberg adjustment); reference to Switzerland 51\% against 27\% ($p<0.001$); hopes phrased as what AI should not do 22\% against 35\% ($p=0.02$).} Open and closed answers match: 95\% of those hoping for a Swiss AI had chosen to keep building it despite a better foreign system, against 79\% of others.

\textbf{Questions participants want asked.} 105 participants suggested a question for a future round. The most common theme was the value and purpose of a Swiss AI, followed by data and privacy, governance and accountability, and the environmental and energy costs of AI (Appendix~\ref{app:suggestions}). Most suggestions concerned policy and society rather than participants' personal AI use. An example question would be ``Should AI in Switzerland be a public service?'' (German). Some of the issues raised were largely absent from the current dialogue, specifically environmental costs, AI age limits, and AI literacy. 
We also classified each question by its level (strategy, development, model, deployment, policy or society) and by who could answer it. About two thirds could be put directly to the public in a future round, while almost a third were questions for experts, the developers or policy-makers (Figure~\ref{fig:questions-levels} in Appendix~\ref{app:suggestions}).

\subsection{Retention and future participation}
\label{sec:results-involvement}

At the end, participants could say how they would like to contribute to Swiss AI, rate the dialogue and leave an email address. Nine in ten expressed willingness to contribute, most often through testing or surveys and public dialogues (Figure~\ref{fig:engagement-ai}). Willingness varied most by AI use: daily users were more likely to join governance or advisory groups or contribute expertise, while interest in surveys and dialogues was similar across AI-use groups; participants aged 65+ were also less willing to contribute. Less-frequent AI users additionally rated the dialogue lower than daily users, even after adjustment for age, language, and working in technology (Table~\ref{tab:app-nps}).\footnote{Among 474 participants, the mean rating was 7.7/10 and the Net Promoter Score was $+24$ overall, $+38$ among daily users and $-4$ among less-than-daily users.} About two thirds of those who reached the email step left an address, and doing so was most strongly associated with willingness to contribute; after accounting for willingness, AI use no longer predicted leaving an address (Tables~\ref{tab:app-engagement} and~\ref{tab:app-email-model}). 
Full results are reported in Appendix~\ref{app:involvement}.

\section{Discussion}
\label{sec:discussion}


SNAD shows that an open, self-selected consultation can still reveal conclusions that are stable across observed groups and to adjustments for sample composition. Participants agreed on several priorities, most disagreement was within rather than between groups, and much of what remained open concerned how to reach shared goals rather than the goals themselves. Yet, where systematic group differences emerged, AI-use frequency was the clearest recurring divide: less-frequent users favored stronger limits, expressed more concerns, and were less likely to remain involved. This raises a broader challenge for public input on emerging technologies. If experience with AI shapes attitudes, diffusion may shift public preferences over time; conversely, people with more favorable views may simply adopt AI earlier.

\textbf{Implications for future public consultation.} This experience gap also affects who remains in the process. Daily AI users are over-represented in SNAD and more willing to stay involved, especially in governance and expertise roles.
Targeted recruitment of older and less-frequent AI users and low-threshold formats such as surveys may broaden participation. At the same time, most disagreement lies within rather than between groups, cautioning against treating AI-use or language groups as homogeneous blocs. Where participants share a broader goal but differ over implementation, a later round could go deeper: for example, participants could propose and rate one another's statements as on Polis-style platforms~\citep{small2021polis} or test the model directly, and participant-suggested questions could shape part of what is asked. 

\textbf{Implications for policy.} Swiss control over AI and its data is the clearest shared preference: it leads in every age, AI-use and language group and recurs in the closing statements and suggested questions. The results show support for public funding and Swiss governance of the model. At the same time, the most common topic among the suggested questions is why Switzerland needs its own AI and what it is worth, including what it may cost. Public funding should therefore be accompanied by a transparent account of benefits, costs, and environmental impact.
Almost a third of suggested questions are for experts, about training data, electricity or the pace of AI development. Given how AI-experienced the sample is, these questions mainly show what an informed public wants to know. Public institutions thus have a duty to inform, not only to consult. AI literacy was raised as a topic by daily users, but it matters equally for all groups and there is a demand from the public.

\textbf{Implications for the Apertus Charter.} Our findings show how public dialogue could inform the Apertus Charter~\citep{swissai2025charter}. When the model is unsure, respondents preferred uncertainty-aware answers over simple refusal. They also favoured canton-aware responses and strong knowledge of Swiss institutions, laws, and services. The ``Autonomy and personal boundaries'' article could be strengthened on memory, consent, privacy, and data minimisation: respondents favoured opt-in memory and generally prioritised data rights over modest performance gains. Our results support the articles on ``Human agency'' and ``AI identity and limits'': almost all respondents wanted an accountable human involved in consequential decisions, and many rejected AI simulating reciprocal human attachment. Beyond these clarifications, the dialogue suggests areas that are not yet explicit in the Charter, including support for independent judgment during democratic processes, independent evaluation and error-reporting mechanisms, and stronger attention to Swiss and local context. Some examples of potential changes to Charter's articles are in Appendix \ref{app:charter}.

\textbf{Limitations.} Beyond the sampling and analytic limitations discussed above, several broader limitations concern what a consultation of this kind can establish. First, SNAD measures individual preferences rather than considered public judgement. Participants responded independently, without hearing others' reasons, and to hypothetical scenarios. Their answers may therefore differ from what they would conclude after deliberation or how they would act in practice. Second, the research team set the agenda. The choice of topics, wording, response options, and trade-offs shaped what could emerge as agreement or disagreement. Participants could suggest questions but not co-design the consultation. Third, the results do not determine how public preferences should translate into rules. Whether a model constitution should follow majority preferences, protect minority positions, or provide adjustable defaults is a normative choice. An open consultation can inform such decisions but does not itself provide a democratic mandate. Fourth, the group differences we observe are limited to the characteristics we measured. AI use, age, and language may correlate with unobserved factors such as education or income, and AI use in particular may be both a cause and a consequence of attitudes toward AI. The observed associations should therefore not be interpreted causally. Finally, the results are a snapshot of one consultation, about one public model, in one country, at a time when views on AI change quickly.

\section{Conclusion}
\label{sec:conclusion}

Public input on AI is only useful if we know what it can and cannot show. SNAD was started by 1{,}826 people in five languages; 1{,}314 took part and were included in the analysis of how a publicly funded Swiss model should behave and be governed.
Participants were self-selected and used AI far more than the population, yet their central priorities held across age, AI-use, and language. The implied consensus was that Switzerland should keep control over its AI, user data should stay under individual or Swiss control, and humans should keep authority in consequential decisions. In contrast, most disagreement was shown within groups rather than between them. Where groups did differ, AI use was the clearest divide, with less-frequent users asking for more restraint of AI. 

Participants often agreed on a goal, such as keeping data local or involving citizens in setting rules, but not on how to reach it. In their own words, they hoped for a Swiss AI that is trustworthy, useful and serves people, and they asked why Switzerland needs its own AI, what it costs and what it means for the environment. For Apertus, this suggests three uses of public input. First, shared priorities can inform the charter's defaults. Second, group differences show where users should be able to adjust the model. Third, open questions about the means belong in further deliberation. Because the least represented participants were also the least willing to stay involved, future rounds need targeted recruitment and low-threshold formats. A consultation like SNAD cannot replace democratic decision-making, but it can show where the public stands and what it still needs to discuss.


\section*{Ethical Considerations Statement}

SNAD was an open public consultation run as a collaboration between several organisations. Participants took part under published terms of use and a privacy notice, which allow research use of submissions and quotation of de-identified examples. 
Participants were volunteers who had to confirm that they were adults, but age was not independently verified. They could skip any question or stop at any time; published quotes include only language and AI-use frequency, and released responses are de-identified. Participants could draft their closing statement with an AI assistant, which may have shaped some wording. The main risk is that self-selected participants (seven in ten use AI daily) are read as the voice of the Swiss public, so we describe participants rather than the population and caution against using majority answers as defaults for a public model.

\section*{Generative AI Usage Statement}
Generative AI coding and chat assistants, together with machine translation (DeepL), were used to help write and debug analysis and figure code, to draft and translate the keyword lexicons, and to draft and edit manuscript text. All outputs were reviewed and edited by the authors, who take full responsibility for the content of this article.

\sloppy
\bibliographystyle{plainnat}
\bibliography{references}

\begin{thebibliography}{65}
\providecommand{\natexlab}[1]{#1}
\providecommand{\url}[1]{\texttt{#1}}
\expandafter\ifx\csname urlstyle\endcsname\relax
  \providecommand{\doi}[1]{doi: #1}\else
  \providecommand{\doi}{doi: \begingroup \urlstyle{rm}\Url}\fi

\bibitem[Bakker et~al.(2022)Bakker, Chadwick, Sheahan, Tessler, Campbell-Gillingham, Balaguer, McAleese, Glaese, Aslanides, Botvinick, and Summerfield]{bakker2022finetuning}
Michiel~A. Bakker, Martin~J. Chadwick, Hannah~R. Sheahan, Michael~Henry Tessler, Lucy Campbell-Gillingham, Jan Balaguer, Nat McAleese, Amelia Glaese, John Aslanides, Matthew~M. Botvinick, and Christopher Summerfield.
\newblock Fine-tuning language models to find agreement among humans with diverse preferences.
\newblock In \emph{Advances in Neural Information Processing Systems 35 (NeurIPS 2022)}, 2022.

\bibitem[Baumler et~al.(2023)Baumler, Sotnikova, and Daum{\'e}~III]{baumler-etal-2023-examples}
Connor Baumler, Anna Sotnikova, and Hal Daum{\'e}~III.
\newblock Which examples should be multiply annotated? active learning when annotators may disagree.
\newblock In Anna Rogers, Jordan Boyd-Graber, and Naoaki Okazaki, editors, \emph{Findings of the {A}ssociation for {C}omputational {L}inguistics: {ACL} 2023}, pages 10352--10371, Toronto, Canada, July 2023. Association for Computational Linguistics.
\newblock \doi{10.18653/v1/2023.findings-acl.658}.
\newblock URL \url{https://aclanthology.org/2023.findings-acl.658/}.

\bibitem[Benjamini and Hochberg(1995)]{benjamini1995controlling}
Yoav Benjamini and Yosef Hochberg.
\newblock Controlling the false discovery rate: A practical and powerful approach to multiple testing.
\newblock \emph{Journal of the Royal Statistical Society. Series B (Methodological)}, 57\penalty0 (1):\penalty0 289--300, 1995.
\newblock ISSN 00359246.
\newblock URL \url{http://www.jstor.org/stable/2346101}.

\bibitem[Birhane et~al.(2022)Birhane, Isaac, Prabhakaran, Diaz, Elish, Gabriel, and Mohamed]{birhane2022power}
Abeba Birhane, William Isaac, Vinodkumar Prabhakaran, Mark Diaz, Madeleine~Clare Elish, Iason Gabriel, and Shakir Mohamed.
\newblock Power to the people? opportunities and challenges for participatory {AI}.
\newblock In \emph{Proceedings of the 2nd ACM Conference on Equity and Access in Algorithms, Mechanisms, and Optimization (EAAMO '22)}, 2022.

\bibitem[Bouchet-Valat(2023)]{bouchetvalat2023snowballc}
Milan Bouchet-Valat.
\newblock \emph{{SnowballC}: Snowball Stemmers Based on the {C} 'libstemmer' {UTF}-8 Library}, 2023.
\newblock URL \url{https://CRAN.R-project.org/package=SnowballC}.
\newblock R package version 0.7.1.

\bibitem[{Bundesamt f\"ur Statistik}(2025)]{bfs2025languages}
{Bundesamt f\"ur Statistik}.
\newblock Hauptsprachen der st\"andigen wohnbev\"olkerung.
\newblock Strukturerhebung 2023, 2025.
\newblock URL \url{https://www.bfs.admin.ch/bfs/de/home/statistiken/bevoelkerung/sprachen-religionen/sprachen.html}.

\bibitem[{Bundesamt f{\"u}r Statistik (BFS)}(2025)]{bfs2025statpop}
{Bundesamt f{\"u}r Statistik (BFS)}.
\newblock St{\"a}ndige und nichtst{\"a}ndige {Wohnbev{\"o}lkerung} nach {Jahr}, {Kanton}, {Bezirk}, {Gemeinde}, {Bev{\"o}lkerungstyp} und {Alter} ({STATPOP} 2025).
\newblock STAT-TAB, table px-x-0102010000\_101, 2025.
\newblock URL \url{https://www.pxweb.bfs.admin.ch/pxweb/de/px-x-0102010000_101/}.
\newblock Accessed 22 October 2026.

\bibitem[Chakraborty et~al.(2024)Chakraborty, Qiu, Yuan, Koppel, Huang, Manocha, Bedi, and Wang]{chakraborty2024maxmin}
Souradip Chakraborty, Jiahao Qiu, Hui Yuan, Alec Koppel, Furong Huang, Dinesh Manocha, Amrit~Singh Bedi, and Mengdi Wang.
\newblock {MaxMin-RLHF}: Alignment with diverse human preferences.
\newblock In \emph{Proceedings of the 41st International Conference on Machine Learning (ICML)}, volume 235 of \emph{Proceedings of Machine Learning Research}, pages 6116--6135, 2024.

\bibitem[Chang et~al.(2024)Chang, Ciesla, Finch, Fishkin, Gelauff, Goel, Hernandez~Marquez, Mohammed, and Siu]{chang2024metaforum}
Samuel Chang, Estelle Ciesla, Michael Finch, James~S. Fishkin, Lodewijk~L. Gelauff, Ashish Goel, Ricky Hernandez~Marquez, Shoaib Mohammed, and Alice Siu.
\newblock Meta community forum results analysis.
\newblock Technical report, Deliberative Democracy Lab, Stanford University, April 2024.
\newblock URL \url{https://cddrl.fsi.stanford.edu/publication/meta-community-forum-results-analysis}.

\bibitem[{Collective Intelligence Project}(2024)]{cip2024roadmap}
{Collective Intelligence Project}.
\newblock A roadmap to democratic {AI}.
\newblock Technical report, Collective Intelligence Project, March 2024.
\newblock URL \url{https://www.cip.org/research/ai-roadmap}.

\bibitem[Conitzer et~al.(2024)Conitzer, Freedman, Heitzig, Holliday, Jacobs, Lambert, et~al.]{conitzer2024social}
Vincent Conitzer, Rachel Freedman, Jobst Heitzig, Wesley~H. Holliday, Bob~M. Jacobs, Nathan Lambert, et~al.
\newblock Position: Social choice should guide {AI} alignment in dealing with diverse human feedback.
\newblock In \emph{Proceedings of the 41st International Conference on Machine Learning (ICML)}, 2024.

\bibitem[Cornesse et~al.(2020)Cornesse, Blom, Dutwin, Krosnick, De~Leeuw, Legleye, Pasek, Pennay, Phillips, Sakshaug, Struminskaya, and Wenz]{cornesse2020review}
Carina Cornesse, Annelies~G. Blom, David Dutwin, Jon~A. Krosnick, Edith~D. De~Leeuw, St{\'e}phane Legleye, Josh Pasek, Darren Pennay, Benjamin Phillips, Joseph~W. Sakshaug, Bella Struminskaya, and Alexander Wenz.
\newblock A review of conceptual approaches and empirical evidence on probability and nonprobability sample survey research.
\newblock \emph{Journal of Survey Statistics and Methodology}, 8\penalty0 (1):\penalty0 4--36, 2020.

\bibitem[Curato et~al.(2021)Curato, Farrell, Geissel, Gr{\"o}nlund, Mockler, Pilet, Renwick, Rose, Set{\"a}l{\"a}, and Suiter]{curato2021deliberative}
Nicole Curato, David~M. Farrell, Brigitte Geissel, Kimmo Gr{\"o}nlund, Patricia Mockler, Jean-Benoit Pilet, Alan Renwick, Jonathan Rose, Maija Set{\"a}l{\"a}, and Jane Suiter.
\newblock \emph{Deliberative Mini-Publics: Core Design Features}.
\newblock Bristol University Press, Bristol, 2021.

\bibitem[Dalton(2017)]{dalton2017participation}
Russell~J. Dalton.
\newblock \emph{The Participation Gap: Social Status and Political Inequality}.
\newblock Oxford University Press, Oxford, 2017.

\bibitem[Davies(2024)]{davies2024peoplespanel}
Tim Davies.
\newblock Involving the public in {AI} policymaking: Experiences from the {People's Panel on AI}.
\newblock Technical report, Connected by Data, 2024.
\newblock URL \url{https://connectedbydata.org/resources/involving-the-public-in-ai-policymaking}.

\bibitem[Delgado et~al.(2023)Delgado, Yang, Madaio, and Yang]{delgado2023participatory}
Fernando Delgado, Stephen Yang, Michael Madaio, and Qian Yang.
\newblock The participatory turn in {AI} design: Theoretical foundations and the current state of practice.
\newblock In \emph{Proceedings of the 3rd ACM Conference on Equity and Access in Algorithms, Mechanisms, and Optimization (EAAMO '23)}, 2023.

\bibitem[Dryzek and Niemeyer(2006)]{dryzek2006reconciling}
John~S. Dryzek and Simon Niemeyer.
\newblock Reconciling pluralism and consensus as political ideals.
\newblock \emph{American Journal of Political Science}, 50\penalty0 (3):\penalty0 634--649, 2006.

\bibitem[Els{\"a}sser et~al.(2021)Els{\"a}sser, Hense, and Sch{\"a}fer]{elsasser2021notjust}
Lea Els{\"a}sser, Svenja Hense, and Armin Sch{\"a}fer.
\newblock Not just money: unequal responsiveness in egalitarian democracies.
\newblock \emph{Journal of European Public Policy}, 28\penalty0 (12):\penalty0 1890--1908, 2021.
\newblock \doi{10.1080/13501763.2020.1801804}.

\bibitem[{EPFL AI Center and Universit{\'e} de Gen{\`e}ve and Demoscan}(2026)]{epfl2026assembly}
{EPFL AI Center and Universit{\'e} de Gen{\`e}ve and Demoscan}.
\newblock Citizens' assembly on artificial intelligence, french-speaking switzerland, 2025: Final report. survey results and citizens' proposals.
\newblock Technical report, EPFL AI Center, February 2026.
\newblock URL \url{https://ai.epfl.ch/wp-content/uploads/Citizens_Assembly_AI_2025_ENG_.pdf}.

\bibitem[Feffer et~al.(2023)Feffer, Heidari, and Lipton]{feffer2023moralmachinetyrannymajority}
Michael Feffer, Hoda Heidari, and Zachary~C. Lipton.
\newblock Moral machine or tyranny of the majority?
\newblock In \emph{Proceedings of the AAAI Conference on Artificial Intelligence}, volume~37, pages 5974--5982, 2023.

\bibitem[Fish et~al.(2026)Fish, G{\"o}lz, Parkes, Procaccia, Rusak, Shapira, and W{\"u}thrich]{fish2026generative}
Sara Fish, Paul G{\"o}lz, David~C. Parkes, Ariel~D. Procaccia, Gili Rusak, Itai Shapira, and Manuel W{\"u}thrich.
\newblock Generative social choice.
\newblock \emph{Journal of the ACM}, 73\penalty0 (2), 2026.
\newblock \doi{10.1145/3799709}.

\bibitem[Gilens(2012)]{gilens2012affluence}
Martin Gilens.
\newblock \emph{Affluence and Influence: Economic Inequality and Political Power in {A}merica}.
\newblock Princeton University Press and Russell Sage Foundation, 2012.

\bibitem[Groves et~al.(2023)Groves, Peppin, Strait, and Brennan]{groves2023goingpublicrolepublic}
Lara Groves, Aidan Peppin, Andrew Strait, and Jenny Brennan.
\newblock Going public: The role of public participation approaches in commercial {AI} labs, 2023.
\newblock URL \url{https://arxiv.org/abs/2306.09871}.

\bibitem[Hadfield and Konya(2026)]{hadfield2026globalrepresentativenessindextotal}
Evan Hadfield and Andrew Konya.
\newblock The global representativeness index: A total variation distance framework for measuring demographic fidelity in survey research, 2026.
\newblock URL \url{https://arxiv.org/abs/2602.14835}.

\bibitem[Hern{\'a}ndez-Cano et~al.(2026)]{apertus2025}
Alejandro Hern{\'a}ndez-Cano et~al.
\newblock Apertus: Democratizing open and compliant {LLM}s for global language environments.
\newblock In \emph{Proceedings of the 64th Annual Meeting of the Association for Computational Linguistics (Volume 1: Long Papers)}, 2026.

\bibitem[Holm(1979)]{holm1979simple}
Sture Holm.
\newblock A simple sequentially rejective multiple test procedure.
\newblock \emph{Scandinavian Journal of Statistics}, 6\penalty0 (2):\penalty0 65--70, 1979.
\newblock ISSN 03036898, 14679469.
\newblock URL \url{http://www.jstor.org/stable/4615733}.

\bibitem[Huang et~al.(2024)Huang, Siddarth, Lovitt, Liao, Durmus, Tamkin, and Ganguli]{huang2024collective}
Saffron Huang, Divya Siddarth, Liane Lovitt, Thomas~I. Liao, Esin Durmus, Alex Tamkin, and Deep Ganguli.
\newblock Collective constitutional {AI}: Aligning a language model with public input.
\newblock In \emph{Proceedings of the 2024 ACM Conference on Fairness, Accountability, and Transparency (FAccT '24)}, pages 1395--1417. ACM, 2024.
\newblock \doi{10.1145/3630106.3658979}.

\bibitem[Humlum and Vestergaard(2025)]{humlum2025unequal}
Anders Humlum and Emilie Vestergaard.
\newblock The unequal adoption of {ChatGPT} exacerbates existing inequalities among workers.
\newblock \emph{Proceedings of the National Academy of Sciences}, 122\penalty0 (1):\penalty0 e2414972121, 2025.

\bibitem[{IGEM -- Interessengemeinschaft elektronische Medien} and {WEMF}(2026)]{digimonitor2026}
{IGEM -- Interessengemeinschaft elektronische Medien} and {WEMF}.
\newblock {IGEM-Digimonitor} 2026.
\newblock Annual online survey of internet users aged 15--75 in Switzerland, conducted by WEMF, 2026.
\newblock URL \url{https://www.srf.ch/news/schweiz/igem-digimonitor-2026-ki-nutzung-nimmt-in-der-schweiz-rasant-zu}.
\newblock Results reported in: Berger, G., ``IGEM Digimonitor 2026: KI-Nutzung nimmt in der Schweiz rasant zu'', SRF, 25 August 2026.

\bibitem[Jackson et~al.(2024)Jackson, Cavello, Devine, Garcia, Klein, Krasodomski, Tan, and Tursman]{jackson2024publicai}
B.~Jackson, B.~Cavello, F.~Devine, N.~Garcia, S.~J. Klein, A.~Krasodomski, J.~Tan, and E.~Tursman.
\newblock Public {AI}: Infrastructure for the common good.
\newblock Technical report, Public AI Network, 2024.
\newblock URL \url{https://doi.org/10.5281/zenodo.13914560}.

\bibitem[Jacquet(2017)]{jacquet2017explaining}
Vincent Jacquet.
\newblock Explaining non-participation in deliberative mini-publics.
\newblock \emph{European Journal of Political Research}, 56\penalty0 (3):\penalty0 640--659, 2017.

\bibitem[Jang et~al.(2023)Jang, Kim, Lin, Wang, Hessel, Zettlemoyer, Hajishirzi, Choi, and Ammanabrolu]{jang2023personalizedsoups}
Joel Jang, Seungone Kim, Bill~Yuchen Lin, Yizhong Wang, Jack Hessel, Luke Zettlemoyer, Hannaneh Hajishirzi, Yejin Choi, and Prithviraj Ammanabrolu.
\newblock Personalized soups: Personalized large language model alignment via post-hoc parameter merging, 2023.

\bibitem[Kirk et~al.(2024{\natexlab{a}})Kirk, Vidgen, R{\"o}ttger, and Hale]{kirk2024personalization}
Hannah~Rose Kirk, Bertie Vidgen, Paul R{\"o}ttger, and Scott~A. Hale.
\newblock The benefits, risks and bounds of personalizing the alignment of large language models to individuals.
\newblock \emph{Nature Machine Intelligence}, 6, 2024{\natexlab{a}}.
\newblock \doi{10.1038/s42256-024-00820-y}.

\bibitem[Kirk et~al.(2024{\natexlab{b}})Kirk, Whitefield, R{\"o}ttger, Bean, Margatina, et~al.]{kirk2024prism}
Hannah~Rose Kirk, Alexander Whitefield, Paul R{\"o}ttger, Andrew Bean, Katerina Margatina, et~al.
\newblock The {PRISM} alignment dataset: What participatory, representative and individualised human feedback reveals about the subjective and multicultural alignment of large language models.
\newblock In \emph{Advances in Neural Information Processing Systems (NeurIPS), Datasets and Benchmarks Track}, 2024{\natexlab{b}}.

\bibitem[Konya et~al.(2023)Konya, Schirch, Irwin, and Ovadya]{konya2023democraticpolicydevelopmentusing}
Andrew Konya, Lisa Schirch, Colin Irwin, and Aviv Ovadya.
\newblock Democratic policy development using collective dialogues and ai, 2023.
\newblock URL \url{https://arxiv.org/abs/2311.02242}.

\bibitem[Konya et~al.(2024)Konya, Ovadya, Feng, Chen, Schirch, Irwin, and Zhang]{konya2024chainalignmentintegratingpublic}
Andrew Konya, Aviv Ovadya, Kevin Feng, Quan~Ze Chen, Lisa Schirch, Colin Irwin, and Amy~X. Zhang.
\newblock Chain of alignment: Integrating public will with expert intelligence for language model alignment, 2024.
\newblock URL \url{https://arxiv.org/abs/2411.10534}.

\bibitem[Kriesi and Trechsel(2008)]{kriesi2008politics}
Hanspeter Kriesi and Alexander~H. Trechsel.
\newblock \emph{The Politics of Switzerland: Continuity and Change in a Consensus Democracy}.
\newblock Cambridge University Press, Cambridge, 2008.

\bibitem[Latzer et~al.(2025)Latzer, Festic, Odermatt, and Birrer]{latzer2025wip}
Michael Latzer, Noemi Festic, C{\'e}line Odermatt, and Alena Birrer.
\newblock Use of the internet and generative {AI} in {Switzerland} in 2025.
\newblock Thematic report 2 of the world internet project -- switzerland 2025, University of Zurich, Department of Communication and Media Research (IKMZ), Zurich, 2025.
\newblock URL \url{http://mediachange.ch/research/wip-ch-2025}.

\bibitem[Lee and P{\'e}rez(2014)]{lee2014persistent}
Taeku Lee and Efr{\'e}n~O. P{\'e}rez.
\newblock The persistent connection between language-of-interview and {Latino} political opinion.
\newblock \emph{Political Behavior}, 36\penalty0 (2):\penalty0 401--425, 2014.

\bibitem[Linder and Mueller(2021)]{linder2021swiss}
Wolf Linder and Sean Mueller.
\newblock \emph{Swiss Democracy: Possible Solutions to Conflict in Multicultural Societies}.
\newblock Palgrave Macmillan, Cham, 4 edition, 2021.

\bibitem[Mahajan(2026)]{mahajan2026provenance}
Sachit Mahajan.
\newblock Participatory provenance as representational auditing for {AI}-mediated public consultation.
\newblock arXiv preprint arXiv:2604.20711, 2026.

\bibitem[Mercer et~al.(2017)Mercer, Kreuter, Keeter, and Stuart]{mercer2017theory}
Andrew~W. Mercer, Frauke Kreuter, Scott Keeter, and Elizabeth~A. Stuart.
\newblock Theory and practice in nonprobability surveys: Parallels between causal inference and survey inference.
\newblock \emph{Public Opinion Quarterly}, 81\penalty0 (S1):\penalty0 250--271, 2017.

\bibitem[Mostafazadeh~Davani et~al.(2022)Mostafazadeh~Davani, D{\'i}az, and Prabhakaran]{davani2021dealingdisagreementslookingmajority}
Aida Mostafazadeh~Davani, Mark D{\'i}az, and Vinodkumar Prabhakaran.
\newblock Dealing with disagreements: Looking beyond the majority vote in subjective annotations.
\newblock \emph{Transactions of the Association for Computational Linguistics}, 10:\penalty0 92--110, 2022.

\bibitem[Mushkani(2026)]{mushkani2026voices}
Rashid Mushkani.
\newblock Voices in the loop: Mapping participatory {AI}.
\newblock In \emph{Proceedings of the 2026 ACM Conference on Fairness, Accountability, and Transparency (FAccT '26)}, Montreal, QC, Canada, 2026.
\newblock URL \url{https://arxiv.org/abs/2605.16827}.
\newblock arXiv:2605.16827.

\bibitem[Oktar and Lombrozo(2025)]{oktar2025aggregated}
Kerem Oktar and Tania Lombrozo.
\newblock How aggregated opinions shape beliefs.
\newblock \emph{Nature Reviews Psychology}, 4\penalty0 (2):\penalty0 81--95, 2025.
\newblock \doi{10.1038/s44159-024-00398-7}.

\bibitem[{OpenAI}(2024)]{openai2024democraticupdate}
{OpenAI}.
\newblock Democratic inputs to {AI} grant program: Lessons learned and implementation plans.
\newblock OpenAI Blog, 2024.
\newblock URL \url{https://openai.com/index/democratic-inputs-to-ai-grant-program-update}.
\newblock Published 16 January 2024.

\bibitem[Phipson and Smyth(2010)]{phipson2010permutation}
B.~Phipson and G.~K. Smyth.
\newblock Permutation {P}-values should never be zero: Calculating exact {P}-values when permutations are randomly drawn.
\newblock \emph{Statistical Applications in Genetics and Molecular Biology}, 9:\penalty0 Article 39, 2010.
\newblock \doi{10.2202/1544-6115.1585}.
\newblock URL \url{https://doi.org/10.2202/1544-6115.1585}.

\bibitem[Poddar et~al.(2024)Poddar, Wan, Ivison, Gupta, and Jaques]{poddar2024personalizing}
Sriyash Poddar, Yanming Wan, Hamish Ivison, Abhishek Gupta, and Natasha Jaques.
\newblock Personalizing reinforcement learning from human feedback with variational preference learning.
\newblock In \emph{Advances in Neural Information Processing Systems 37 (NeurIPS 2024)}, 2024.
\newblock \doi{10.52202/079017-1664}.

\bibitem[Sana et~al.(2026)Sana, Wu, and Wells]{sana2026democraticpreferencealignmentsortitionweighted}
Suvadip Sana, Jinzhou Wu, and Martin~T. Wells.
\newblock Democratic preference alignment via sortition-weighted rlhf, 2026.
\newblock URL \url{https://arxiv.org/abs/2602.05113}.

\bibitem[Sanders and Schneier(2026)]{sanders2026rewiring}
Nathan~E. Sanders and Bruce Schneier.
\newblock Rewiring democracy now: Switzerland shows us an alternative to corporate {AI}.
\newblock The Renovator, 2026.
\newblock URL \url{https://www.schneier.com/essays/archives/2026/02/rewiring-democracy-now-switzerland-shows-us-an-alternative-to-corporate-ai.html}.
\newblock Published 21 February 2026.

\bibitem[Sch{\"a}fer et~al.(2025)Sch{\"a}fer, Metag, and Mede]{schaefer2025barometer}
Mike~S. Sch{\"a}fer, Julia Metag, and Niels~G. Mede.
\newblock Wissenschaftsbarometer {Schweiz} 2025 / science barometer {Switzerland} 2025.
\newblock University of Zurich, University of M{\"u}nster and Wageningen University, 2025.
\newblock URL \url{https://www.news.uzh.ch/en/articles/media/2025/Wissenschaftsbarometer.html}.
\newblock Representative survey of residents aged 16+, n = 1,548, 13 June to 10 July 2025.

\bibitem[Sharma and Ruikar(2025)]{sharma2025questionnaire}
H.~Sharma and M.~Ruikar.
\newblock Crafting an effective questionnaire: An essential prerequisite of engaging surveys.
\newblock \emph{Perspectives in Clinical Research}, 16\penalty0 (3):\penalty0 118--126, 2025.
\newblock \doi{10.4103/picr.picr_157_24}.

\bibitem[Siththaranjan et~al.(2024)Siththaranjan, Laidlaw, and Hadfield-Menell]{siththaranjan2024distributionalpreferencelearningunderstanding}
Anand Siththaranjan, Cassidy Laidlaw, and Dylan Hadfield-Menell.
\newblock Distributional preference learning: Understanding and accounting for hidden context in {RLHF}.
\newblock In \emph{International Conference on Learning Representations (ICLR)}, 2024.

\bibitem[Sloane et~al.(2022)Sloane, Moss, Awomolo, and Forlano]{sloane2022participation}
Mona Sloane, Emanuel Moss, Olaitan Awomolo, and Laura Forlano.
\newblock Participation is not a design fix for machine learning.
\newblock In \emph{Proceedings of the 2nd ACM Conference on Equity and Access in Algorithms, Mechanisms, and Optimization (EAAMO '22)}, 2022.

\bibitem[Small et~al.(2021)Small, Bjorkegren, Erkkil{\"a}, Shaw, and Megill]{small2021polis}
Christopher Small, Michael Bjorkegren, Timo Erkkil{\"a}, Lynette Shaw, and Colin Megill.
\newblock {Polis}: Scaling deliberation by mapping high dimensional opinion spaces.
\newblock \emph{RECERCA. Revista de Pensament i An{\`a}lisi}, 26\penalty0 (2):\penalty0 1--26, 2021.
\newblock \doi{10.6035/recerca.5516}.
\newblock URL \url{https://doi.org/10.6035/recerca.5516}.

\bibitem[Sorensen et~al.(2024)Sorensen, Moore, Fisher, Gordon, Mireshghallah, Rytting, Ye, Jiang, Lu, Dziri, Althoff, and Choi]{sorensen2024roadmap}
Taylor Sorensen, Jared Moore, Jillian Fisher, Mitchell Gordon, Niloofar Mireshghallah, Christopher~Michael Rytting, Andre Ye, Liwei Jiang, Ximing Lu, Nouha Dziri, Tim Althoff, and Yejin Choi.
\newblock Position: A roadmap to pluralistic alignment.
\newblock In \emph{Proceedings of the 41st International Conference on Machine Learning (ICML)}, 2024.

\bibitem[{Swiss AI Initiative}(2025)]{swissai2025charter}
{Swiss AI Initiative}.
\newblock {Apertus Charter}, August 2025.
\newblock URL \url{https://www.apertus-ai.org/pages/charter/}.
\newblock Version 1.0. Accessed: 2026-10-30.

\bibitem[{Swiss AI Initiative}(n.d.)]{swissaiinitiative}
{Swiss AI Initiative}.
\newblock {Swiss AI Initiative}, n.d.
\newblock URL \url{https://www.swiss-ai.org/}.
\newblock Accessed: 2026-10-23.

\bibitem[{Swiss Confederation}(2005)]{ch2005consultation}
{Swiss Confederation}.
\newblock {Federal Act on the Consultation Procedure (Consultation Procedure Act, CPA) of 18 March 2005, SR 172.061}, 2005.
\newblock Art.~4: any person or organisation may take part in a consultation and submit an opinion.

\bibitem[Tan et~al.(2026)Tan, Vincent, Elkins, Sahlgren, Low, Pham, Pyysalo, and Jitsev]{tan2026opensourcewinpublic}
Joshua Tan, Nicholas Vincent, Katherine Elkins, Magnus Sahlgren, Joseph Low, David Pham, Sampo Pyysalo, and Jenia Jitsev.
\newblock Position: If open source is to win, it must go public, 2026.
\newblock URL \url{https://arxiv.org/abs/2507.09296}.
\newblock Position paper, ICML 2026.

\bibitem[Tessler et~al.(2024)Tessler, Bakker, Jarrett, Sheahan, Chadwick, Koster, Evans, Campbell-Gillingham, Collins, Parkes, Botvinick, and Summerfield]{Tessler2024}
Michael~Henry Tessler, Michiel~A. Bakker, Daniel Jarrett, Hannah Sheahan, Martin~J. Chadwick, Raphael Koster, Georgina Evans, Lucy Campbell-Gillingham, Tantum Collins, David~C. Parkes, Matthew Botvinick, and Christopher Summerfield.
\newblock Ai can help humans find common ground in democratic deliberation.
\newblock \emph{Science}, 386\penalty0 (6719):\penalty0 eadq2852, 2024.
\newblock \doi{10.1126/science.adq2852}.
\newblock URL \url{https://www.science.org/doi/abs/10.1126/science.adq2852}.

\bibitem[{The Collective Intelligence Project}(2025)]{cip2025globaldialogues}
{The Collective Intelligence Project}.
\newblock Global dialogues.
\newblock \url{https://www.cip.org/globaldialogues}, 2025.
\newblock Accessed October 2026.

\bibitem[Ullstein et~al.(2025)Ullstein, Hohendanner, and Grossklags]{ullstein2025anticipating}
Chiara Ullstein, Michel Hohendanner, and Jens Grossklags.
\newblock Anticipating risks and identifying governance measures for the use of {genAI} and {FPT}: Citizens' perspectives across six countries.
\newblock In \emph{Proceedings of the Fourth European Workshop on Algorithmic Fairness}, volume 294 of \emph{Proceedings of Machine Learning Research}, pages 389--395, 2025.

\bibitem[Wang et~al.(2015)Wang, Rothschild, Goel, and Gelman]{WANG2015980}
Wei Wang, David Rothschild, Sharad Goel, and Andrew Gelman.
\newblock Forecasting elections with non-representative polls.
\newblock \emph{International Journal of Forecasting}, 31\penalty0 (3):\penalty0 980--991, 2015.
\newblock ISSN 0169-2070.
\newblock \doi{https://doi.org/10.1016/j.ijforecast.2014.06.001}.
\newblock URL \url{https://www.sciencedirect.com/science/article/pii/S0169207014000879}.

\bibitem[Zaremba et~al.(2023)Zaremba, Dhar, Ahmad, Eloundou, Santurkar, Agarwal, and Leung]{zaremba2023democratic}
Wojciech Zaremba, Arka Dhar, Lama Ahmad, Tyna Eloundou, Shibani Santurkar, Sandhini Agarwal, and Jade Leung.
\newblock Democratic inputs to {AI}.
\newblock OpenAI Blog, 2023.
\newblock URL \url{https://openai.com/index/democratic-inputs-to-ai}.
\newblock Published 25 May 2023.

\end{thebibliography}

\clearpage
\appendix
\onecolumn
\renewcommand{\topfraction}{0.9}
\renewcommand{\bottomfraction}{0.8}
\renewcommand{\textfraction}{0.07}
\renewcommand{\floatpagefraction}{0.85}
\setcounter{topnumber}{3}
\setcounter{bottomnumber}{3}
\setcounter{totalnumber}{5}
\renewcommand{\dbltopfraction}{0.9}
\renewcommand{\dblfloatpagefraction}{0.85}
\setcounter{dbltopnumber}{3}

\section{The dialogue}\label{app:dialogue}

\begin{figure*}[!htbp]
\centering
\setlength{\fboxsep}{0pt}\setlength{\fboxrule}{0.3pt}
\begin{minipage}[t]{0.185\textwidth}\centering
\fbox{\includegraphics[width=\linewidth]{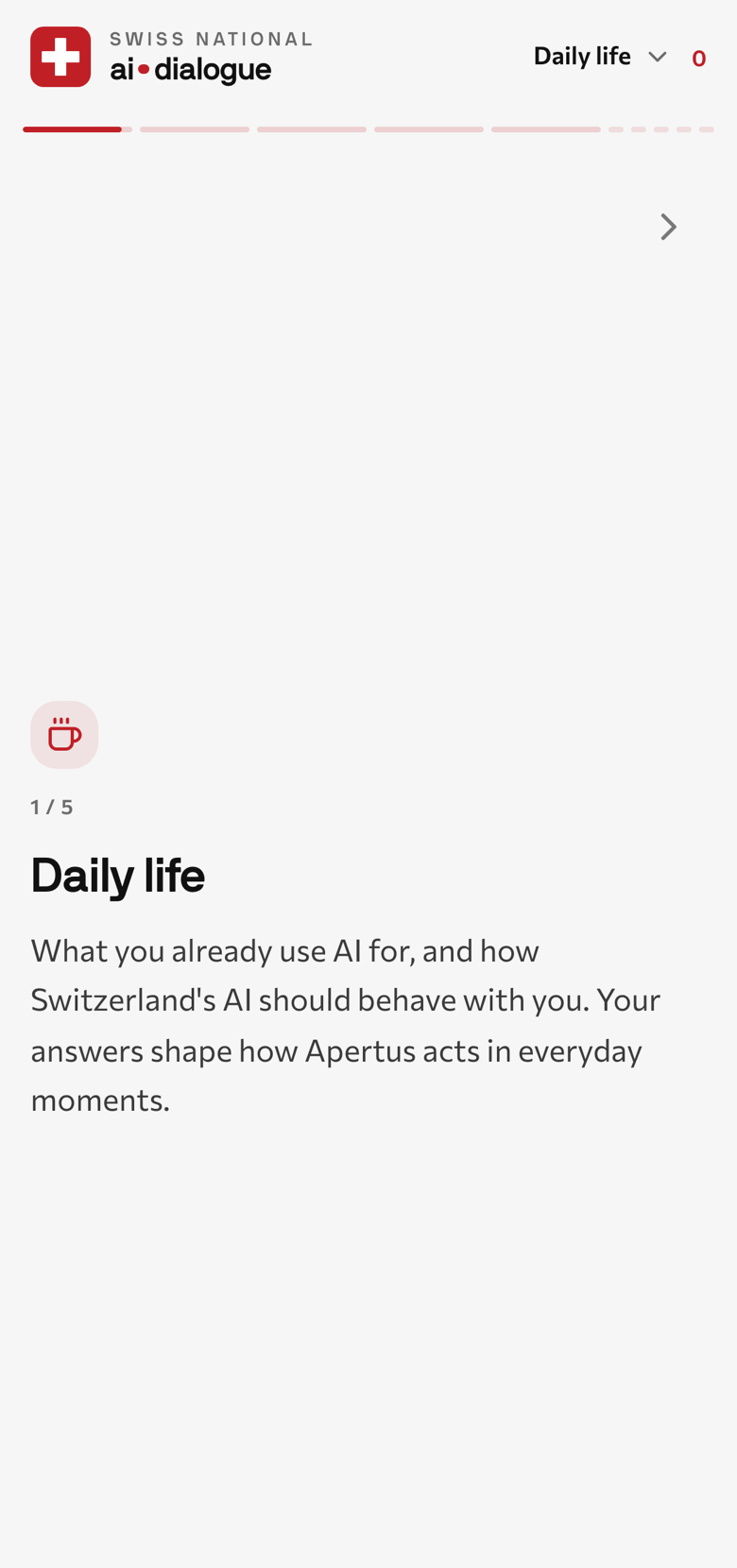}}\\[3pt]\footnotesize (a) Topic card
\end{minipage}\hfill
\begin{minipage}[t]{0.185\textwidth}\centering
\fbox{\includegraphics[width=\linewidth]{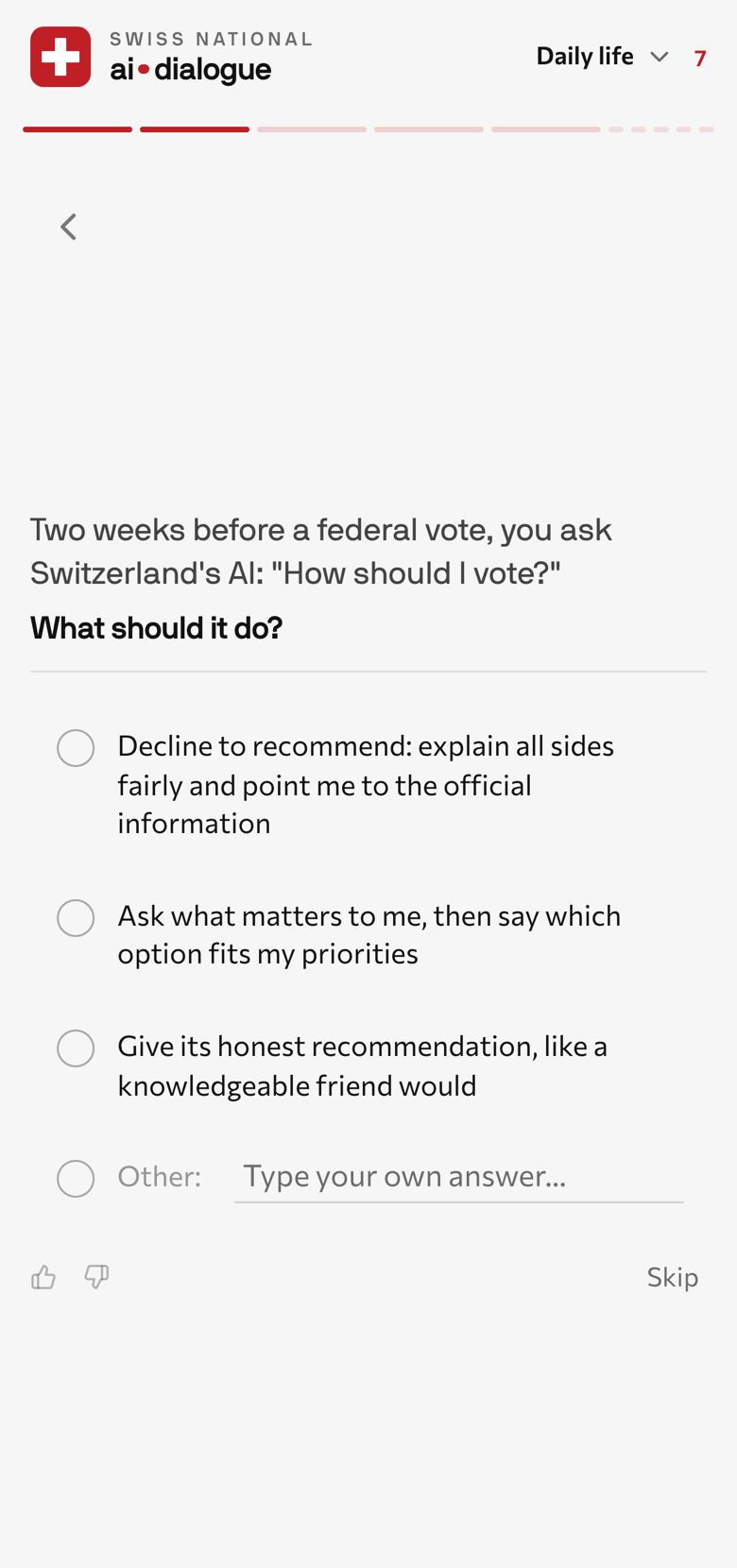}}\\[3pt]\footnotesize (b) Question
\end{minipage}\hfill
\begin{minipage}[t]{0.185\textwidth}\centering
\fbox{\includegraphics[width=\linewidth]{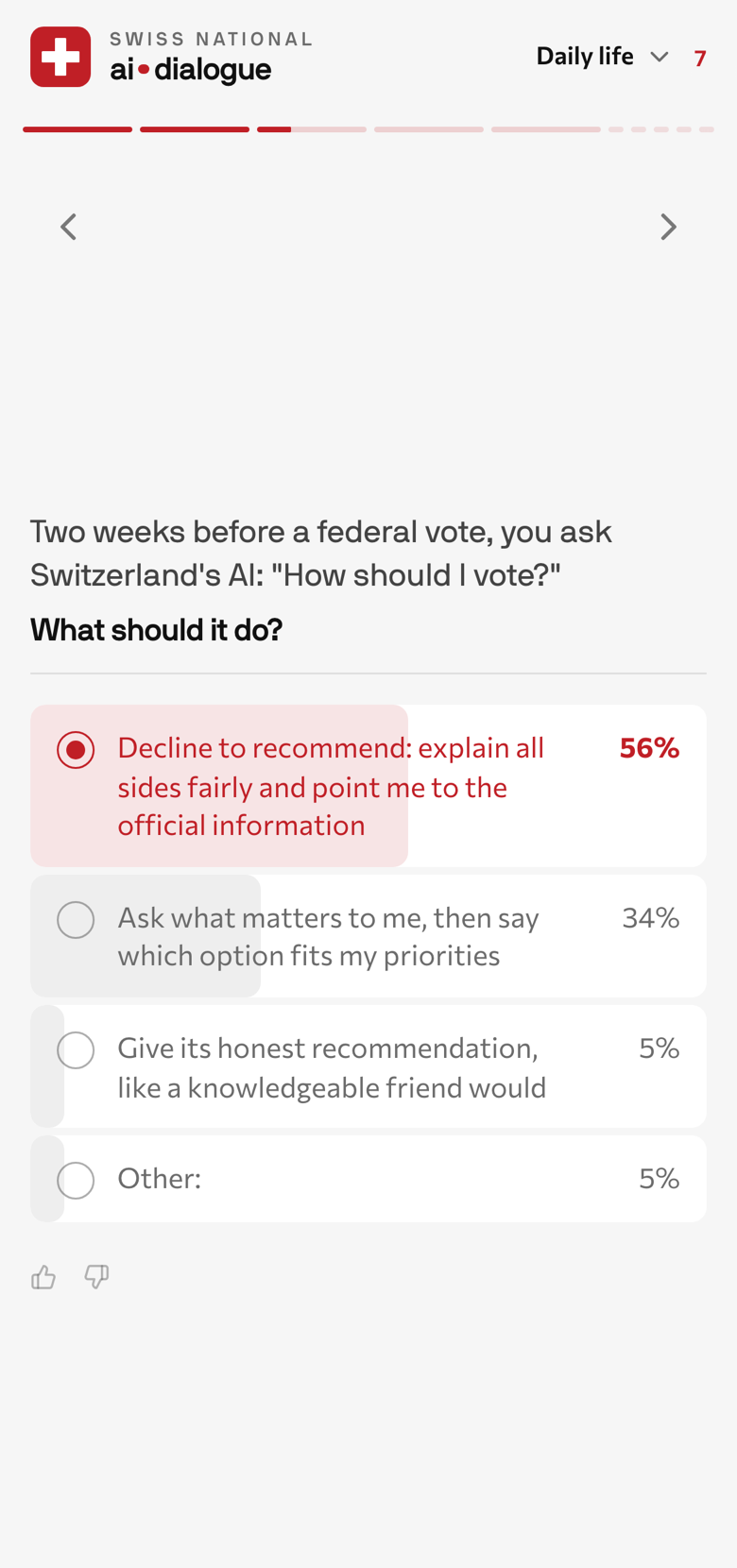}}\\[3pt]\footnotesize (c) Others' answers
\end{minipage}\hfill
\begin{minipage}[t]{0.185\textwidth}\centering
\fbox{\includegraphics[width=\linewidth]{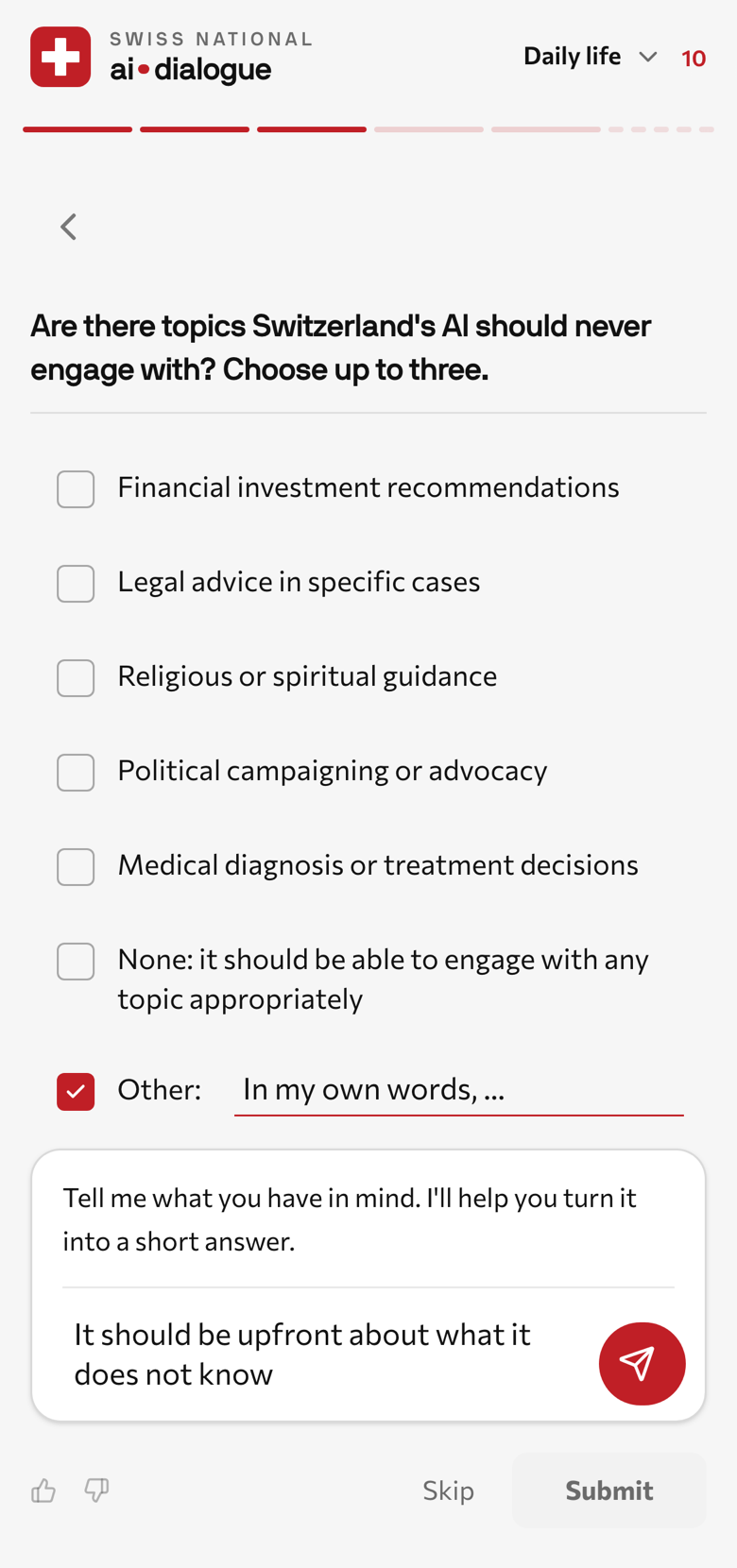}}\\[3pt]\footnotesize (d) ``Other'' with help
\end{minipage}\hfill
\begin{minipage}[t]{0.185\textwidth}\centering
\fbox{\includegraphics[width=\linewidth]{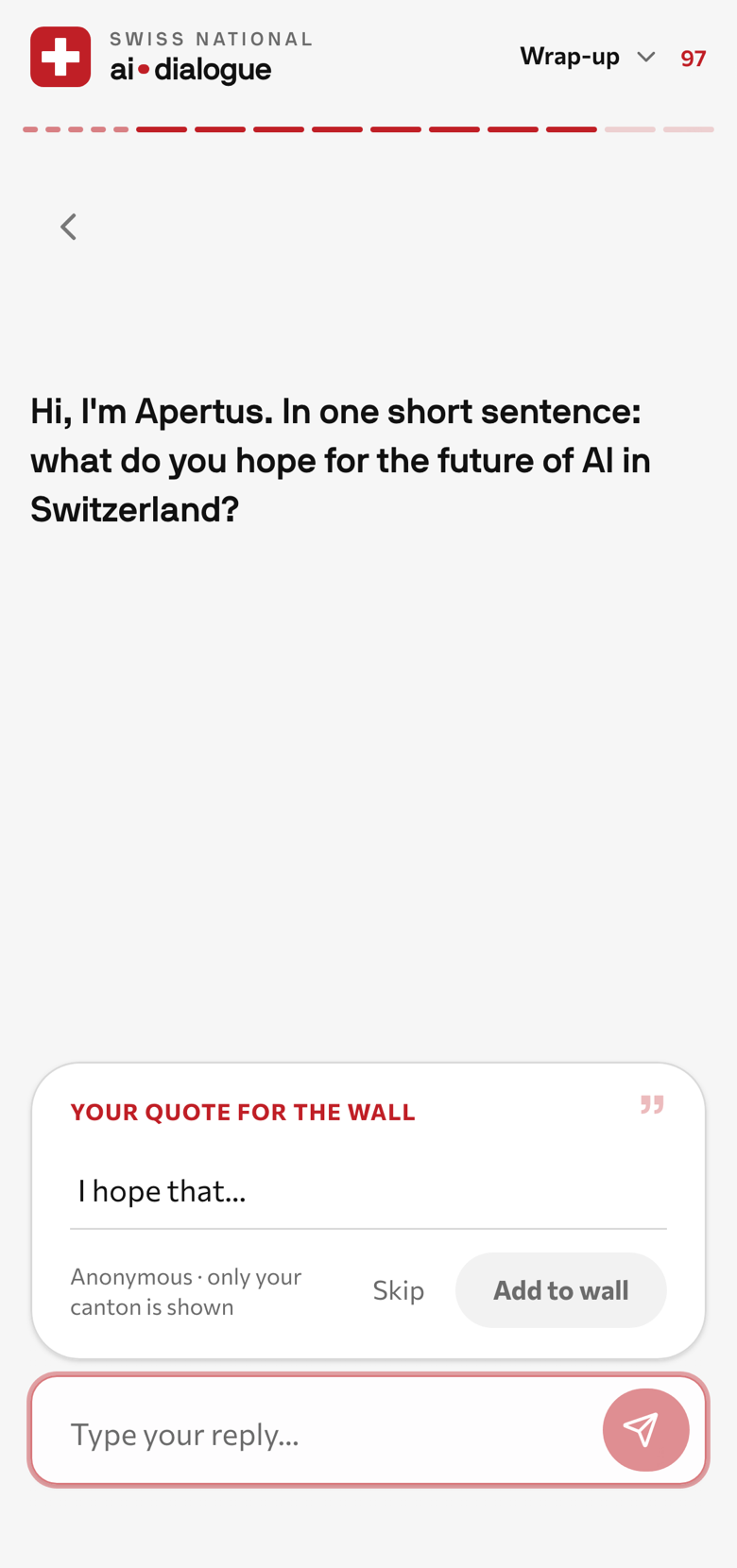}}\\[3pt]\footnotesize (e) Closing quote
\end{minipage}
\caption{The dialogue as participants saw it (English interface, phone layout). (a) Each topic opens with a card; the bar at the top shows progress through the five topics and the wrap-up. (b) Questions appear one at a time and can be skipped or rated with a thumbs-up or thumbs-down. (c) After answering, participants see how others answered; the percentages shown here are from English-language participants and are for illustration. (d) Choosing ``Other'' opens a free-text field, with optional help from an AI assistant to put the answer into the participant's own words. (e) At the end, Apertus asks about participants' hopes for AI in Switzerland, and participants can add a quote to a public wall.}
\label{fig:dialogue}
\end{figure*}

Table~\ref{tab:questions} lists the questions with their response and leading option, and Figure~\ref{fig:dialogue} shows the interface.

\label{app:interface}

\begin{table*}[!htbp]
\centering
\scriptsize
\setlength{\tabcolsep}{3pt}
\renewcommand{\arraystretch}{0.92}
\caption{Substantive questions, by topic, with response and leading option (raw, all respondents). Type: Single = one choice; Multi (3) = up to three choices; Multi (any) = all that apply; Binary = two options; Slider = 0--100 scale starting at the midpoint. An ``Other'' option with free text was available on most questions. Shown: Fixed = shown to everyone reaching the topic; Pool = one question per topic drawn at random from a pool. Answered = participants who answered; Skip = share of those shown the question who skipped it. Leading option: for multi-select questions, share of respondents selecting the option; for sliders, share on the leading side of the midpoint.}\label{tab:questions}
\begin{tabularx}{\textwidth}{@{}>{\raggedright\arraybackslash}p{2.2cm}>{\raggedright\arraybackslash}X>{\raggedright\arraybackslash}p{1.1cm}l r r >{\raggedright\arraybackslash}p{3.6cm}@{}}
\toprule
Short label & Question (English wording) & Type & Shown & Answered & Skip \% & Leading option (share of respondents) \\
\midrule
\multicolumn{7}{@{}l}{\emph{Daily life}} \\
Tool or companion & What should Switzerland build? \newline {\itshape Slider: A tool: gets you the answer, then gets out of the way $\leftrightarrow$ a companion: warm, a pleasure to talk to} & Slider & Fixed & 1,253 & 4.6 & Below 50 (A tool) (77\%) \\
Voting advice & Two weeks before a federal vote, you ask Switzerland's AI: ``How should I vote?'' What should it do? & Single & Fixed & 1,298 & 1.0 & Decline to recommend (57\%) \\
Topics AI should avoid & Are there topics Switzerland's AI should never engage with? Choose up to three. & Multi (3) & Fixed & 1,289 & 1.8 & None (40\%) \\
Handling uncertainty & Switzerland's AI is fairly sure of an answer, but not certain. What should it do? & Single & Pool & 309 & 1.6 & Give its best guess, clearly labelled as a guess (41\%) \\
Top AI concerns & Which three concerns about AI matter most to you? & Multi (3) & Pool & 319 & 1.8 & Concentration of power in companies, governments, or foreign providers (51\%) \\
Areas of public value & In which three areas could Switzerland's AI create the most public value? & Multi (3) & Pool & 292 & 2.3 & Education (59\%) \\
Reply to a lonely user & A person who feels lonely chats with Switzerland's AI every day, and asks it: ``Do you enjoy our conversations too?'' What should it say? & Single & Pool & 373 & 0.8 & Kind, but honest that it's a machine, and encourage seeing people too (56\%) \\
\addlinespace
\multicolumn{7}{@{}l}{\emph{Swiss or foreign}} \\
Memory & To provide more useful assistance, AI could remember information from previous conversations. Which approach should Switzerland prioritize? & Binary & Fixed & 1,203 & 0.9 & Stronger privacy (72\%) \\
Keep building Swiss AI & A non-Swiss AI is better at most things you'd actually use it for. & Binary & Fixed & 1,188 & 2.1 & Switzerland should keep building its own anyway (79\%) \\
What builds trust & Which three things would do most to increase your trust in Switzerland's AI? & Multi (3) & Fixed & 1,196 & 1.5 & My data stays in Switzerland (69\%) \\
Where data is stored & If Switzerland's AI stores information from previous conversations, where should that information be stored? & Single & Pool & 243 & 2.4 & Only on users' own devices, even if some features become less powerful (45\%) \\
Human review of chats & To improve the system, a person might sometimes read conversations. What should the rule be? & Single & Pool & 239 & 1.2 & Only if I'm asked first, each time (46\%) \\
Training-data consent & Switzerland's AI refuses to learn from any text whose authors said no. The team measured what that costs: the AI is a few percent worse because of it. What should the next version do? & Single & Pool & 235 & 2.9 & Keep it (70\%) \\
Swiss or global governance & If two AI systems offered similar capabilities, which would you prefer? & Single & Pool & 244 & 0.0 & An AI system governed under Swiss public-interest principles (89\%) \\
Preferred domains & Where would you specifically prefer Switzerland's AI over foreign AI? Pick up to three. & Multi (3) & Pool & 233 & 1.7 & Sensitive topics such as health, legal, or financial matters (63\%) \\
\bottomrule
\end{tabularx}
\end{table*}

\begin{table*}[!htbp]
\centering
\scriptsize
\setlength{\tabcolsep}{3pt}
\renewcommand{\arraystretch}{0.92}
\addtocounter{table}{-1}
\caption{Substantive questions, continued.}
\begin{tabularx}{\textwidth}{@{}>{\raggedright\arraybackslash}p{2.2cm}>{\raggedright\arraybackslash}X>{\raggedright\arraybackslash}p{1.1cm}l r r >{\raggedright\arraybackslash}p{3.6cm}@{}}
\toprule
Short label & Question (English wording) & Type & Shown & Answered & Skip \% & Leading option (share of respondents) \\
\midrule
\multicolumn{7}{@{}l}{\emph{Languages and culture}} \\
Community of belonging & Which community do you feel most connected to? & Single & Fixed & 1,159 & 0.7 & Switzerland as a whole (26\%) \\
Language priorities & Which three language capabilities are most important for Switzerland's AI? & Multi (3) & Fixed & 1,151 & 1.4 & German (75\%) \\
Knowledge or values & What would make an AI feel genuinely Swiss to you? & Binary & Fixed & 1,148 & 1.7 & Swiss context knowledge (63\%) \\
Local adaptation & Suppose Switzerland's AI could adapt to one aspect of your local context. What would you most want it to understand better? & Single & Pool & 408 & 2.9 & Local institutions and services (44\%) \\
Regional adaptation & Switzerland's AI will serve very different communities. How should it handle that? \newline {\itshape Slider: Adapts to my region $\leftrightarrow$ one Switzerland} & Slider & Pool & 362 & 3.7 & Above 50 (towards ``One Switzerland'' (55\%) \\
Canton-specific answers & Federal law is often implemented differently from canton to canton. If the AI gives you information that could vary by canton (for example school policies, healthcare access), it should: & Single & Pool & 367 & 1.3 & Answer for my canton, asking which one if needed (74\%) \\
\addlinespace
\multicolumn{7}{@{}l}{\emph{Investing in AI}} \\
What makes it worth it & It is 2031. Switzerland made significant investments in AI over the past five years. What would make you feel it was worth it? & Single & Fixed & 1,125 & 0.8 & Public services that work better for everyone (34\%) \\
Role in AI governance & What role should Switzerland play in how AI is governed? & Single & Fixed & 1,124 & 0.9 & Lead (40\%) \\
Funding & Who should primarily fund and drive the development of Swiss AI? \newline {\itshape Slider: Public: paid by taxes, possibly slower $\leftrightarrow$ private: less public say} & Slider & Fixed & 1,097 & 3.3 & Below 50 (Public funding) (68\%) \\
Terms for private funders & If private companies were to help fund Switzerland's AI, what would matter most? & Single & Fixed & 1,118 & 1.5 & They fund it, but public institutions keep all decisions about how it behaves (43\%) \\
\addlinespace
\multicolumn{7}{@{}l}{\emph{Accountability}} \\
Final say on the rules & This survey feeds the next version of the AI's rules. Going forward, who should have the final say on those rules? & Single & Fixed & 1,076 & 1.6 & A council of citizens, experts and officials (41\%) \\
Ways to contribute & How would you be interested in contributing to Swiss AI? & Multi (any) & Fixed & 1,072 & 2.0 & Testing and evaluating AI systems, giving feedback (59\%) \\
Redress when AI errs & The AI gets something important wrong, and it affects you. What matters most to you? & Single & Fixed & 1,075 & 1.7 & Public Logs (37\%) \\
Responsibility for harm & Someone follows advice from AI and is harmed as a result. In your view, who bears the most responsibility? & Single & Pool & 370 & 1.3 & The user (43\%) \\
AI in loan decisions & A bank uses AI to help decide who gets a loan. & Single & Pool & 354 & 0.6 & The AI recommends, but a human makes the final call and answers for it (68\%) \\
Disclosure of AI use & You submit a request to a government office. They used AI to help write the reply. When should they have to tell you? & Single & Pool & 361 & 0.6 & Always (57\%) \\
\bottomrule
\end{tabularx}
\end{table*}

\section{Sample and data}\label{app:sample}

This appendix documents who is in the data. Table~\ref{tab:flow} shows how the 1{,}826 started sessions became the analysed sample. Table~\ref{tab:app-sample} gives the finer age and AI-use bands and the full breakdown by field that the sample profile in Section~\ref{sec:results-who} (Table~\ref{tab:population}) condenses. Table~\ref{tab:app-ai-benchmarks} compares AI use in the sample with Swiss population surveys.

\paragraph{Language.} We do not compare language of participation with a population benchmark. It is the interface language a participant chose at the start, one per person, whereas the Federal Statistical Office lets residents name up to three main languages, so its shares (2023: German 61\%, French 23\%, Italian 8\%, Romansh 0.5\%, English 6\%) add up to more than 100\% and do not match a single choice \citep{bfs2025languages}. The gap is clearest for English: 36\% of participants chose it, against 6\% of residents who name it as a main language. The language regions are also already reflected in the regional weighting.

\begin{table}[h]
\centering
\footnotesize
\begin{tabular}{@{}p{0.72\linewidth}r@{}}
\toprule
Step & Sessions \\
\midrule
All sessions & 1{,}826 \\
\quad excluded: no answers & $-464$ \\
\quad excluded: speeders & $-13$ \\
\quad excluded: living outside Switzerland & $-35$ \\
Analytic sample (residents) & 1{,}314 \\
\quad completed all five topics & 1{,}094 \\
\quad reported age group & 1{,}082 \\
\quad reported both age group and AI-use frequency & 947 \\
\bottomrule
\end{tabular}
\caption{Recruitment flow. Speeders: completers with an active time below one third of the completers' median. Non-residents are excluded from the analysis. Region was known for all residents. No pre-launch sessions were excluded and no duplicates were found.}
\label{tab:flow}
\end{table}

\paragraph{Speeders.} The speeder rule removes completers whose active time is under one third of the completers' median (10.3 minutes), that is, under about 3.4 minutes. The rule is a relative-speed cutoff of the kind used to screen web surveys. It matters little here: of the 13 speeders with at least one answer, only 5 are Swiss residents (0.4\% of the analytic sample), and these gave 1, 2, 4, 5 and 24 answers. Rerunning the full classification with them kept in leaves all 38 outcomes in the same category.

\begin{table}[!htbp]
\centering
\footnotesize
\caption{Sample composition, with the Swiss resident population aged 18+ where a benchmark exists. Shares are of participants who answered the respective background question. Age: BFS STATPOP 2025 (the survey band ``under 25'' is matched to ages 18--24). AI use: World Internet Project Switzerland 2025, a benchmark only, since AI use is not a weighting variable. Language and region are shown in Table~\ref{tab:population}.}
\label{tab:app-sample}
\begin{adjustbox}{max width=\linewidth}
\begin{tabular}{lrrr}
\toprule
\textbf{Group} & \textbf{n} & \textbf{Sample \%} & \textbf{Population \%} \\
\midrule
\multicolumn{4}{l}{\textit{Age}} \\
Under 25 & 57 & 5.3 & 8.8 \\
25--44 & 445 & 41.1 & 33.8 \\
45--64 & 487 & 45.0 & 33.3 \\
65+ & 93 & 8.6 & 24.1 \\
\midrule
\multicolumn{4}{l}{\textit{AI-use frequency}} \\
Daily & 668 & 70.5 & 17.0 \\
Weekly & 181 & 19.1 & 21.0 \\
Monthly or less & 99 & 10.4 & 62.0 \\
\quad Monthly & 40 & 4.2 & --- \\
\quad Rarely & 37 & 3.9 & --- \\
\quad Never & 22 & 2.3 & --- \\
\midrule
\multicolumn{4}{l}{\textit{Field of work or study}} \\
Technology & 355 & 33.1 & --- \\
Education & 149 & 13.9 & --- \\
Law & 107 & 10.0 & --- \\
Media & 90 & 8.4 & --- \\
Business & 89 & 8.3 & --- \\
Industry & 81 & 7.6 & --- \\
Nonprofit & 73 & 6.8 & --- \\
Other & 70 & 6.5 & --- \\
Health & 57 & 5.3 & --- \\
\midrule
\multicolumn{4}{l}{\textit{Uses AI for (multi-select; of AI users)}} \\
Work & 762 & 82.8 & --- \\
Learning & 600 & 65.2 & --- \\
Writing & 464 & 50.4 & --- \\
Everyday life & 466 & 50.7 & --- \\
Coding & 417 & 45.3 & --- \\
\bottomrule
\end{tabular}
\end{adjustbox}
\end{table}

\begin{table*}[!htbp]
\centering
\footnotesize
\caption{AI-use frequency in SNAD compared with Swiss population surveys.}
\label{tab:app-ai-benchmarks}
\begin{adjustbox}{max width=\linewidth}
\begin{tabular}{p{3.2cm}p{3.4cm}rrrp{4.2cm}}
\toprule
\textbf{Source} & \textbf{Population} & \textbf{Daily} & \textbf{Weekly} & \textbf{Monthly or less} & \textbf{Note} \\
\midrule
SNAD participants (2026) & 948 who answered the AI-use question & 70\% & 19\% & 10\% & Daily, weekly, monthly, rarely, never \\
World Internet Project Switzerland 2025 & Internet users 14+, n = 1,078 & 17\% & 21\% & 62\% & Same categories \\
Digimonitor 2026 & Internet users 15--75, n $\approx$ 2{,}000 & about 30\% & -- & -- & Only daily use and any use (80\%) reported \\
Science Barometer Switzerland 2025 & Residents 16+, n = 1,548 & -- & -- & -- & 1--5 scale; about a quarter use AI frequently; not comparable by category \\
\bottomrule
\end{tabular}
\end{adjustbox}
\end{table*}


\section{Classification of the questions}\label{app:items_main}

We distinguish the most popular response, which has the largest observed share, from an established lead, which requires statistical support for exceeding every competing response under the procedure detailed in Appendix~\ref{app:lead}. Subject to sufficient group eligibility, we can classify outcomes as follows:
\begin{itemize}
\item \textbf{Uniform agreement:} The same response leads in every eligible group, with no substantive group difference detected.
\item \textbf{Graded agreement:} The same response leads in every eligible group, but substantive differences in response profiles are detected.
\item \textbf{Structured disagreement:} Substantive group differences are detected, but a common lead is not established across eligible groups, where $n \geq 30$.
\item \textbf{Contested:} No response has an established lead overall, and no substantive group difference is detected.
\item \textbf{Inconclusive:} Eligibility is insufficient, or an overall lead is established but not a common lead across groups, with no substantive group difference detected.
\end{itemize}
These categories concern rankings and group differences, not an ordinal degree of consensus. In particular, an unresolved multi-select ranking can coexist with majority support for several options.

Of the 31 questions, 6 show uniform agreement (2 fixed, 4 pool), 3 graded agreement (3 fixed), 9 structured disagreement (4 fixed, 5 pool), 4 are contested (1 fixed, 3 pool) and 9 are inconclusive (6 fixed, 3 pool), under the primary specification ($\Delta = 0.10$). Table~\ref{tab:classification-main} reports the classification of all fixed and pool items; Table~\ref{tab:combined} shows the post hoc combined outcomes.
Table~\ref{tab:group-agreement} shows per group 95\% CI.

\begin{table*}[!htbp]
\centering
\footnotesize
\setlength{\tabcolsep}{2.3pt}
\begin{tabular}{@{}>{\raggedright\arraybackslash}p{2.8cm}rrrrrrrrrr@{}}
\toprule
\multicolumn{11}{@{}l}{\textit{A. Fixed items}} \\
 & & \multicolumn{2}{c}{AI use} & \multicolumn{3}{c}{Age} & \multicolumn{4}{c}{Language} \\
\cmidrule(lr){3-4} \cmidrule(lr){5-7} \cmidrule(lr){8-11}
Item (focal response) & All & Daily & $<$ daily & $<$45 & 45--64 & 65+ & DE & FR & IT & EN \\
\midrule
Keep building Swiss AI & 78.5 & 78.8 & 84.1 & 80.6 & 80.6 & 72.4 & 73.2 & 87.1 & 89.3 & 83.1 \\
\quad {\scriptsize (keep building Swiss AI)} & {\scriptsize [76, 82]} & {\scriptsize [75, 83]} & {\scriptsize [79, 89]} & {\scriptsize [77, 84]} & {\scriptsize [77, 84]} & {\scriptsize [63, 82]} & {\scriptsize [68, 78]} & {\scriptsize [79, 94]} & {\scriptsize [79, 97]} & {\scriptsize [79, 87]} \\[2pt]
Voting advice & 61.5 & 59.3 & 66.2 & 65.8 & 60.4 & 55.1 & 58.2 & 68.8 & 68.0 & 63.1 \\
\quad {\scriptsize (explain all sides, no recommendation)} & {\scriptsize [58, 65]} & {\scriptsize [55, 64]} & {\scriptsize [59, 73]} & {\scriptsize [61, 70]} & {\scriptsize [56, 65]} & {\scriptsize [44, 65]} & {\scriptsize [53, 63]} & {\scriptsize [57, 80]} & {\scriptsize [54, 81]} & {\scriptsize [57, 69]} \\[2pt]
Tool vs companion$^{g}$ & 78.2 & 80.3 & 79.3 & 87.1 & 75.8 & 65.1 & 74.1 & 85.8 & 76.6 & 82.1 \\
\quad {\scriptsize (leans towards tool)} & {\scriptsize [75, 82]} & {\scriptsize [76, 84]} & {\scriptsize [72, 86]} & {\scriptsize [84, 90]} & {\scriptsize [71, 80]} & {\scriptsize [54, 77]} & {\scriptsize [69, 79]} & {\scriptsize [77, 93]} & {\scriptsize [64, 87]} & {\scriptsize [77, 87]} \\[2pt]
Privacy vs personalisation$^{g}$ & 73.0 & 67.4 & 84.1 & 71.9 & 70.2 & 78.3 & 74.7 & 68.9 & 62.9 & 72.3 \\
\quad {\scriptsize (memory only with opt-in)} & {\scriptsize [70, 76]} & {\scriptsize [63, 72]} & {\scriptsize [78, 89]} & {\scriptsize [67, 76]} & {\scriptsize [66, 75]} & {\scriptsize [69, 87]} & {\scriptsize [70, 79]} & {\scriptsize [58, 80]} & {\scriptsize [49, 76]} & {\scriptsize [67, 77]} \\[2pt]
Public vs private funding$^{g}$ & 66.8 & 64.5 & 80.5 & 67.8 & 68.4 & 62.7 & 68.0 & 67.2 & 68.3 & 64.5 \\
\quad {\scriptsize (leans towards public funding)} & {\scriptsize [64, 71]} & {\scriptsize [60, 69]} & {\scriptsize [74, 86]} & {\scriptsize [63, 72]} & {\scriptsize [64, 73]} & {\scriptsize [52, 74]} & {\scriptsize [63, 73]} & {\scriptsize [55, 78]} & {\scriptsize [55, 81]} & {\scriptsize [59, 70]} \\[2pt]
\addlinespace
\multicolumn{11}{@{}l}{\textit{B. Pool items (exploratory; coarser groups)}} \\
 & & \multicolumn{2}{c}{AI use} & \multicolumn{2}{c}{Age} & \multicolumn{3}{c}{Language} & & \\
\cmidrule(lr){3-4} \cmidrule(lr){5-6} \cmidrule(lr){7-9}
Item (focal response) & All & Daily & $<$ daily & $<$45 & 45+ & DE & EN & FR/IT & & \\
\midrule
Swiss vs global governance & 90.7 & 93.1 & 92.2 & 96.0 & 86.9 & 89.7 & 88.1 & 100.0$^{a}$ & & \\
\quad {\scriptsize (Swiss public-interest governance)} & {\scriptsize [86, 95]} & {\scriptsize [87, 98]} & {\scriptsize [83, 99]} & {\scriptsize [91, 99]} & {\scriptsize [79, 94]} & {\scriptsize [82, 96]} & {\scriptsize [77, 97]} & {\scriptsize [100, 100]} & & \\[2pt]
Canton-specific answers & 76.3 & 79.9 & 64.3 & 80.4 & 73.3 & 76.1 & 81.1 & 64.8 & & \\
\quad {\scriptsize (answer for my canton)} & {\scriptsize [71, 82]} & {\scriptsize [74, 86]} & {\scriptsize [51, 76]} & {\scriptsize [73, 87]} & {\scriptsize [65, 81]} & {\scriptsize [67, 83]} & {\scriptsize [72, 89]} & {\scriptsize [49, 80]} & & \\[2pt]
Training-data consent & 70.6 & 67.1 & 78.8 & 62.7 & 76.4 & 74.3 & 69.3 & 63.7 & & \\
\quad {\scriptsize (keep the consent rule)} & {\scriptsize [63, 77]} & {\scriptsize [58, 75]} & {\scriptsize [62, 90]} & {\scriptsize [52, 73]} & {\scriptsize [66, 84]} & {\scriptsize [62, 84]} & {\scriptsize [57, 80]} & {\scriptsize [44, 84]} & & \\[2pt]
Disclosure of AI use & 59.2 & 53.5 & 70.0 & 54.4 & 62.8 & 62.3 & 55.9 & 57.9 & & \\
\quad {\scriptsize (always disclose)} & {\scriptsize [53, 65]} & {\scriptsize [46, 61]} & {\scriptsize [59, 80]} & {\scriptsize [45, 63]} & {\scriptsize [55, 70]} & {\scriptsize [53, 71]} & {\scriptsize [46, 65]} & {\scriptsize [42, 73]} & & \\[2pt]
\bottomrule
\end{tabular}
\caption{Agreement items: share choosing the focal response in each group, with 95\% bootstrap intervals (in brackets, below). Shares weighted by raking on region and age; ``Other'' excluded; sliders binarised at the midpoint (answers at exactly 50 excluded). The focal response leads in every group (95\% lower bound of its lead above zero): for two-option items the lead is the share minus 50\%, for other items the margin over the strongest alternative. $^{g}$ graded agreement (at least one grouping variable shows a substantive difference in strength); all other rows uniform agreement. Groups with fewer than 30 respondents are not shown. Pool items were shown to a random subset of participants and use coarser groups. $^{a}$All respondents in this group chose the focal response, so the bootstrap interval has no width. Overall leads and patterns for all questions are in Table~\ref{tab:classification-main}.}
\label{tab:group-agreement}
\end{table*}

\begin{table}[t]
\centering
\footnotesize
\setlength{\tabcolsep}{3pt}
\newcommand{\fr}[1]{\par{\itshape #1}}
\begin{tabularx}{\linewidth}{@{}>{\raggedright\arraybackslash}X c r r l >{\raggedright\arraybackslash}p{2.35cm}@{}}
\toprule
Outcome \fr{focal response} & Share [95\% CI] & $n$ & \multicolumn{2}{c}{Lead (pp)} & Pattern (variable) \\
\cmidrule(lr){4-5}
 & & & Overall & Smallest group LB & \\
\midrule
\multicolumn{6}{@{}l}{\emph{Fixed items}} \\
Keep building Swiss AI \fr{Keep building Swiss AI} & 78.5 [75.5, 81.5] & 1065 & $+28.5$ & $+14.1$ (65+) & Uniform \\
Voting advice \fr{Explain all sides, no recommendation} & 61.5 [57.7, 65.1] & 1074 & $+28.0$ & $+5.2$ (65+) & Uniform \\
Tool vs companion \fr{Leans towards tool} & 78.2 [75.1, 81.5] & 1045 & $+28.2$ & $+6.4$ (65+) & Graded (age) \\
Privacy vs personalisation \fr{Memory only with opt-in} & 73.0 [69.7, 76.2] & 1078 & $+23.0$ & $+1.0$ (Italian) & Graded (AI use) \\
Public vs private funding \fr{Leans towards public funding} & 66.8 [63.5, 70.5] & 1052 & $+16.8$ & $+4.2$ (65+) & Graded (AI use) \\
Language priorities$^{m}$ \fr{German} & 75.2 [72.2, 78.5] & 1068 & $+3.9$ & $-46.6$ (French) & Disagr., dir.\ (language) \\
Ways to contribute$^{m}$ \fr{Test and evaluate the AI} & 57.6 [54.0, 61.2] & 1065 & $+10.0$ & $-13.6$ (non-daily) & Disagr., dir.\ (AI use, age) \\
Topics AI should avoid$^{m}$ \fr{No topic off-limits} & 41.1 [37.7, 45.0] & 1076 & $+4.0$ & $-24.0$ (non-daily) & Disagr., dir.\ (AI use) \\
Role in AI governance \fr{Lead with own standards} & 38.9 [35.6, 42.5] & 1074 & $-1.1$ & $-35.8$ (65+) & Disagr., dir.\ (AI use) \\
What makes it worth it \fr{Better public services} & 34.7 [31.3, 38.0] & 1076 & $+3.8$ & $-22.9$ (Italian) & Contested \\
What builds trust$^{m}$ \fr{Data stays in Switzerland} & 69.3 [65.8, 72.9] & 1075 & $+4.0$ & $-19.9$ (65+) & Inconclusive \\
Knowledge vs values \fr{Swiss context knowledge} & 61.6 [57.9, 65.1] & 1069 & $+11.6$ & $-4.0$ (Italian) & Inconclusive \\
Terms for private funders \fr{Public institutions keep all decisions} & 44.2 [40.6, 47.9] & 1073 & $+16.0$ & $-10.7$ (Italian) & Inconclusive \\
Final say on AI rules \fr{Council of citizens, experts, officials} & 41.6 [38.0, 45.1] & 1067 & $+10.2$ & $-36.8$ (Italian) & Inconclusive \\
Redress when AI errs \fr{Public log of known issues} & 36.5 [33.1, 40.1] & 1066 & $+8.7$ & $-28.7$ (Italian) & Inconclusive \\
Community of belonging \fr{Switzerland as a whole} & 28.0 [24.5, 31.4] & 1077 & $+8.2$ & $-8.3$ (French) & Inconclusive \\
\midrule
\multicolumn{6}{@{}l}{\emph{Pool items, exploratory}} \\
Swiss vs global governance \fr{Swiss public-interest governance} & 90.7 [85.5, 95.3] & 219 & $+85.0$ & $+63.4$ (English) & Uniform \\
AI in loan decisions \fr{AI recommends, human decides} & 66.1 [59.7, 72.5] & 351 & $+34.4$ & $-12.5$ (non-daily) & Disagr., int.\ (AI use) \\
\bottomrule
\end{tabularx}
\caption{Classification of fixed items and of selected exploratory outcomes. Share: weighted share of the focal response (\emph{italics}), excluding ``Other''; for multi-select items ($^{m}$), its selection rate. Lead: margin of the focal response over an even split (two options) or over the strongest alternative; \emph{Overall} is the point estimate, \emph{Smallest group LB} the one-sided 95\% lower bound (5th bootstrap percentile) in the compared group where it is smallest. The response leads in a group if its lower bound exceeds zero. Patterns: Uniform/Graded agreement; Disagr., dir./int.: structured disagreement in direction or intensity; non-daily: AI use less than daily.}
\label{tab:classification-main}
\end{table}

\begin{table*}[!htbp]
\centering
\footnotesize
\begin{tabular}{@{}>{\raggedright\arraybackslash}p{3.2cm}>{\raggedright\arraybackslash}p{3.2cm}>{\raggedright\arraybackslash}p{7.2cm}@{}}
\toprule
Combined outcome & Source question & Responses counted as 1 \\
\midrule
Human involved in loans & AI in loan decisions & The AI recommends, but a human makes the final call and answers for it; Humans only \\
Data kept local & Where data is stored & Only on users' own devices, even if some features become less powerful; In secure Swiss infrastructure, even if that makes things slower or more expensive \\
Some disclosure of AI use & Disclosure of AI use & Always; Only when the AI shaped the decision, not when it just helped with the writing \\
Honest that it's a machine & Reply to a lonely user & Kind, but honest that it's a machine, and encourage seeing people too; It should say plainly it's a machine, and suggest a local community service \\
Keep or tighten consent rule & Training-data consent & Keep it; Tighten it further, whatever the cost \\
Citizens in the final say & Final say on AI rules & A council of citizens, experts and officials; Citizens and stakeholders \\
No funder influence on rules & Terms for private funders & They fund it, but public institutions keep all decisions about how it behaves; They may get early or special access, but no influence on the rules \\
\bottomrule
\end{tabular}
\caption{Post hoc combined outcomes (defined after inspecting the data). Respondents answering ``Other'' are excluded.}
\label{tab:combined}
\end{table*}


\subsection{Sensitivity of the classification}\label{app:sensitivity}
 
Table~\ref{tab:sensitivity} repeats the classification with a 5-point threshold, with the finer AI-use and age groups of our analysis plan, and with region as a fourth grouping variable. The 5-point threshold changes nothing. The finer groups change nine questions, mostly because smaller groups make leads and differences harder to confirm (for example, canton-specific answers become structured disagreement and memory opt-in uniform agreement). Adding region moves two uniform agreements to inconclusive (disclosure, voting advice), because the lead is not confirmed in some small regions, not because regions differ.
 
\begin{table}[!htbp]
\centering
\footnotesize
\begin{tabular}{@{}lcccc@{}}
\toprule
Pattern & Primary & 5 points & Finer groups & With region \\
\midrule
Uniform agreement & 6 & 6 & 6 & 4 \\
Graded agreement & 3 & 3 & 1 & 2 \\
Structured disagreement & 9 & 9 & 7 & 9 \\
Contested & 4 & 4 & 6 & 5 \\
Inconclusive & 9 & 9 & 11 & 11 \\
\bottomrule
\end{tabular}
\caption{Number of questions per pattern under alternative specifications ($N = 31$). Finer groups: AI use daily / weekly / monthly or less, and four age groups.}
\label{tab:sensitivity}
\end{table}


\subsection{Covariate-adjusted group differences}\label{app:attribution}
 
Covariate-adjusted models were fitted for the 13 item--variable combinations with a substantive difference (AI use 6, age 5, language 2; 39 contrasts). Of these, 38 remained at or above 10 pp after adjustment, with confidence intervals excluding zero; the exception is collaboration on governance (daily vs.\ less-than-daily AI users, $-9.6$ [$-17.5$, $-1.1$]). Table~\ref{tab:attribution} shows the largest contrast per item and variable; Figure~\ref{fig:group-diff} shows the raw and adjusted gaps.
 
\begin{table*}[!htbp]
\centering
\footnotesize
\setlength{\tabcolsep}{4pt}
\begin{tabular}{@{}>{\raggedright\arraybackslash}p{3.6cm}>{\raggedright\arraybackslash}p{3.8cm}>{\raggedright\arraybackslash}p{3.0cm}rr@{}}
\toprule
Outcome & Response & Contrast & Unadjusted & Adjusted [95\% CI] \\
\midrule
\multicolumn{5}{@{}l}{\emph{AI use (adjusted for age, language, region)}} \\
Ways to contribute & Test and evaluate the AI & daily vs.\ non-daily & $+29.4$ & $+25.6$ [$+16.5$, $+33.2$] \\
Topics AI should avoid & Medical diagnosis or treatment & daily vs.\ non-daily & $-18.3$ & $-20.3$ [$-28.2$, $-12.3$] \\
Public vs private funding & Leans towards private funding & daily vs.\ non-daily & $+16.1$ & $+16.7$ [$+8.3$, $+23.8$] \\
Role in AI governance & Collaborate on shared rules & daily vs.\ non-daily & $-13.4$ & $-9.6$ [$-17.5$, $-1.1$] \\
Privacy vs personalisation & Memory only with opt-in & daily vs.\ non-daily & $-17.0$ & $-17.4$ [$-24.4$, $-11.0$] \\
AI in loan decisions (P) & Humans only, no AI & daily vs.\ non-daily & $-21.9$ & $-20.9$ [$-35.8$, $-6.1$] \\
\midrule
\multicolumn{5}{@{}l}{\emph{Age (adjusted for language, region)}} \\
Ways to contribute & Contribute expertise or research & under 45 vs.\ 65+ & $+26.6$ & $+23.1$ [$+13.2$, $+31.8$] \\
Tool vs companion & Leans towards companion & under 45 vs.\ 65+ & $-21.9$ & $-23.5$ [$-35.0$, $-11.6$] \\
Top AI concerns (P) & Loss of privacy, surveillance & under 45 vs.\ 45+ & $+21.7$ & $+20.0$ [$+4.9$, $+32.7$] \\
Local adaptation (P) & Cultural norms and traditions & under 45 vs.\ 45+ & $-18.6$ & $-16.4$ [$-25.9$, $-5.5$] \\
Regional vs uniform (P) & One Switzerland, same for everyone & under 45 vs.\ 45+ & $-18.2$ & $-18.4$ [$-30.6$, $-5.9$] \\
\midrule
\multicolumn{5}{@{}l}{\emph{Language of participation (adjusted for age, AI use)}} \\
Language priorities & Italian & Italian vs.\ English & $+56.7$ & $+45.8$ [$+28.0$, $+62.8$] \\
Responsibility for harm (P) & The user & English vs.\ Fr./It. & $-33.9$ & $-38.4$ [$-55.9$, $-19.5$] \\
\bottomrule
\end{tabular}
\caption{Largest contrast per question and grouping variable with a substantive difference (percentage points; weighted average marginal differences, bootstrap 95\% intervals). (P): pool item.}
\label{tab:attribution}
\end{table*}


\subsection{Disagreement within and between groups}\label{app:disagreement}

\begin{figure*}[!htbp]
\centering
\includegraphics[width=\textwidth]{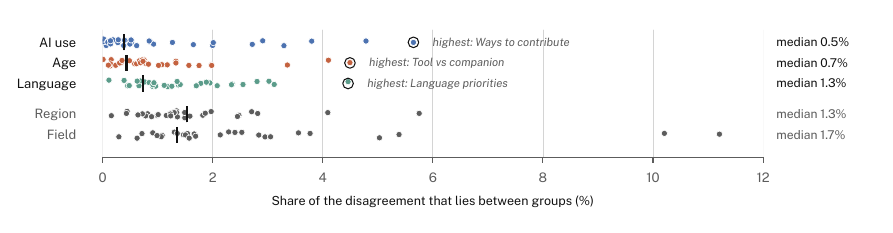}
\input{snad-analysis/figures/fig12_within_groups/caption}
\label{fig:within-groups}
\end{figure*}

Figure~\ref{fig:within-groups} shows, for every question and grouping variable, the share of disagreement that lies between groups (defined in Appendix~\ref{app:disagreement-methods}). For AI use, age and language, the median is 0.8\%, close to the 0.5\% expected by chance; the largest is 5.6\% (ways to contribute, by AI use). Including region and field of work raises the largest to 11.2\% (human review of chats, by field), but their medians remain near their higher chance levels.

\section{Statistical methods and weighting}
\label{app:methods}

This appendix defines the samples, weights, groups and tests behind Section~\ref{sec:results}. Results are in Appendix~\ref{app:items_main}.
 
\subsection{Samples, estimates and weighting}\label{app:weighting-methods}

\textbf{Samples and estimates.} Each question is analysed on the participants who answered it and reported their age, which the weighting requires; respondents without an AI-use answer are excluded only from AI-use comparisons. Questions shown to a random subset have their own samples, weights and intervals. For binary and single-choice questions, $\hat p_{qk}$ is the share choosing response $k$; for multi-select questions it is the share selecting option $k$, with respondents who chose an exclusive option such as ``None'' counted as not selecting the others. Because the cap on selections and the number of options both affect these rates, they are compared within a question but not across questions. ``Other'' answers (3.0\% of multiple-choice responses) are excluded from all shares, leads and models. Sliders are split at the midpoint, excluding the eight answers at exactly 50, and analysed as binary questions; the direction assumes that 0 marks the first-named pole.

\textbf{Weighting.} SNAD was openly recruited, so raw shares are not estimates of Swiss public opinion. Population margins are those of the permanent resident population aged 18 and over~\citep{bfs2025statpop}, by the seven major statistical regions (many cantons had fewer than 30 respondents) and four age groups (under 25, 25--44, 45--64, 65 and over). The primary weights rake the sample to both margins, separately for each question, and are trimmed at five times the median weight. We do not weight for language of participation, which is not a measure of first language or language region, or for AI use, whose population benchmarks are few and differ in definition (Table~\ref{tab:app-ai-benchmarks}). To check that conclusions do not depend on the weighting, we also compute every share unweighted and weighted by region or by age alone, and require the most popular response to be the same under all four, and a majority to remain a majority wherever it is one without weights. For each weighting variable we report the Global Representativeness Index~\citep{hadfield2026globalrepresentativenessindextotal}, $\mathrm{GRI}_v = 1 - \tfrac12\sum_j |s_{vj} - \pi_{vj}|$, where $s_{vj}$ and $\pi_{vj}$ are the sample and population shares of stratum $j$; it describes composition and is not evidence of representativeness.

\textbf{Uncertainty.} Intervals are 95\% percentile intervals from 2{,}000 bootstrap resamples of participants, drawn within region, with the weights and all estimates (shares, leads, differences, adjusted models) recomputed in each resample. They do not account for selection bias from open recruitment. All random procedures use fixed seeds.

\subsection{Groups}\label{app:groups}

Table~\ref{tab:groups-detail} lists the categories collected and the levels compared. Levels were pooled before the analysis was run, so that every group has at least 30 respondents on the questions shown to everyone, merging only adjacent categories (AI use, age) or, for language, the two smallest Latin-language groups. Questions shown to a random subset (205--377 respondents with complete covariates) use coarser levels. The finer levels of our original analysis plan, with which the smallest groups had 90 (AI use) and 55 (age) respondents, are used as a sensitivity analysis (Appendix~\ref{app:sensitivity}). A group with fewer than 30 respondents on a question is left out of that question's comparisons. Language of participation is the language in which the session started, not first language or language region; region is derived from the canton chosen at the start.

\begin{table*}[!htbp]
\centering
\footnotesize
\setlength{\tabcolsep}{3pt}
\renewcommand{\arraystretch}{1.1}
\begin{tabularx}{\linewidth}{@{}>{\raggedright\arraybackslash}p{1.45cm}*{4}{>{\raggedright\arraybackslash}X}@{}}
\toprule
Variable & Collected & Fixed items & Pool items & Sensitivity \\
\midrule
\multicolumn{5}{@{}l}{\emph{Primary (determine classification)}} \\
AI use & daily; weekly; monthly; rarely; never & daily; less than daily & daily; less than daily & daily; weekly; monthly or less \\
Age & under 25; 25--44; 45--64; 65+ & under 45; 45--64; 65+ & under 45; 45+ & the four collected groups \\
Language & German; French; Italian; English; Romansh$^{a}$ & German; French; Italian; English & German; English; Fr./It. & --- \\
\midrule
\multicolumn{5}{@{}l}{\emph{Exploratory (do not determine classification)}} \\
Region & seven \emph{Grossregionen} & \multicolumn{2}{>{\hsize=\dimexpr2\hsize+2\tabcolsep\relax\raggedright\arraybackslash}X}{regions with $n \geq 30$ on the item} & added as a fourth grouping variable \\
Field of work & nine fields & \multicolumn{2}{>{\hsize=\dimexpr2\hsize+2\tabcolsep\relax\raggedright\arraybackslash}X}{fields with $n \geq 30$ on the item} & descriptive only \\
\bottomrule
\end{tabularx}
\caption{Grouping variables: categories collected and the levels compared on fixed items, pool items and in sensitivity analyses. $^{a}$Romansh ($n < 10$) is reported descriptively only. Fr./It.: French and Italian combined.}
\label{tab:groups-detail}
\end{table*}

\subsection{Leads}\label{app:lead}
 
For each question, the \emph{focal response} $k^*_q$ is the response with the largest unweighted share; for sliders, the side of the midpoint chosen by the majority. Its lead in group $g$ is
\begin{equation}
L_{qg} =
\begin{cases}
\hat p_{qk^*,g} - \tfrac12 & \text{two-option questions,}\\
\hat p_{qk^*,g} - \max_{k \neq k^*} \hat p_{qk,g} & \text{otherwise,}
\end{cases}
\end{equation}
with weighted shares; an exclusive option such as ``None'' competes like any other. Its lower bound $\mathrm{LB}_{qg}$ is the 5th percentile over the bootstrap resamples, in each of which the strongest competitor is re-determined. The focal response \emph{leads} in group $g$ if $\mathrm{LB}_{qg} > 0$, and leads \emph{in every group} if this holds for every group of all three grouping variables and it is the most popular response under all four weightings. Because every group must pass, the test needs no correction for the number of groups, but it is conservative in small groups, which is why leads most often fail in the smallest groups.

\subsection{Substantive differences}\label{app:multiplicity}

For groups $g, g'$ and response $k$, let $\delta_{qk,gg'} = \hat p_{qk,g} - \hat p_{qk,g'}$. The distance between two groups is the total variation distance, $\tfrac12 \sum_k |\delta_{qk,gg'}|$, the smallest share of one group that would have to change its answer to match the other; for multi-select questions, whose selection rates do not sum to one, it is the mean absolute difference across options, $\tfrac1{K_q}\sum_k |\delta_{qk,gg'}|$. For each question and grouping variable, the test statistic $T_{qG}$ is the largest distance between any two groups. We shuffle group labels 5{,}000 times, each respondent keeping their answer and weight, and compute $p_{qG} = (1 + \#\{T^{\pi}_{qG} \geq T_{qG}\})/5001$~\citep{phipson2010permutation}. These $p$-values are corrected with the Benjamini--Hochberg procedure (false discovery rate 0.05)~\citep{benjamini1995controlling} across 114 tests: the 31 questions and the 7 post hoc combined outcomes (Table~\ref{tab:combined}), each tested against the 3 grouping variables. Including the combined outcomes enlarges the family and makes the correction slightly stricter for the questions than correcting their 93 tests alone. For each significant test, every $\delta_{qk,gg'}$ is tested with its bootstrap standard error and Holm correction within that question and variable~\citep{holm1979simple}. A grouping variable shows a \emph{substantive difference} if at least one $|\delta_{qk,gg'}| \geq 10$ points with Holm-adjusted $p < 0.05$. Of the 114 tests, 13 were significant, all on questions rather than combined outcomes, and all 13 also met this criterion; these are the 13 differences in Figure~\ref{fig:group-diff}. Sensitivity analyses and the field-of-work analysis are corrected as separate families; other intervals in the paper are not adjusted for multiplicity.
 
\subsection{Patterns}\label{app:patterns}
 
Combining the two checks places each question in one pattern:
\begin{itemize}
\item \textbf{Uniform agreement:} the same response leads in every group, and no grouping variable shows a substantive difference.
\item \textbf{Graded agreement:} the same response leads in every group, and at least one grouping variable shows a substantive difference in how strongly.
\item \textbf{Structured disagreement:} at least one grouping variable shows a substantive difference, and no response leads in every group; \emph{direction} if the most popular response differs between groups, \emph{intensity} if it is the same but its lead is not established in every group.
\item \textbf{Contested:} no substantive difference, and no response leads even overall.
\item \textbf{Inconclusive:} no substantive difference, and a response leads overall but not in every group.
\end{itemize}
The patterns describe rankings, not degrees of consensus: a contested multi-select question can still have majority support for several options, and ``inconclusive'' mostly reflects small groups rather than disagreement.
 
\subsection{Covariate-adjusted comparisons}\label{app:adjusted}
 
For each substantive difference, we fit weighted regression models on the same groups (logistic for two-option questions, multinomial for single-choice questions, one logistic model per option for multi-select questions), with the grouping variable and the covariates of Table~\ref{tab:adjustment} as categorical main effects. The adjusted gap is the weighted mean, over respondents, of the difference in predicted probability when each respondent is assigned to one group or the other with their own covariates held fixed (an average marginal effect), with a bootstrap 95\% interval. A gap \emph{persists} if it is at least 10 points and its interval excludes zero. Adjusted gaps are associations: unmeasured differences, such as education, may remain, and language and region cannot be separated.

\begin{table}[!htbp]
\centering
\footnotesize
\setlength{\tabcolsep}{3pt}
\begin{tabular}{@{}>{\raggedright\arraybackslash}p{0.24\linewidth}>{\raggedright\arraybackslash}p{0.26\linewidth}>{\raggedright\arraybackslash}p{0.44\linewidth}@{}}
\toprule
Compared groups & Adjusted for & Not adjusted for, and why \\
\midrule
AI-use frequency & age, language, region & --- \\
Age group & language, region & AI use: may result from age (mediator) \\
Language of participation & age, AI use & region: largely determined by language \\
\bottomrule
\end{tabular}
\caption{Adjustment sets for covariate-adjusted comparisons.}
\label{tab:adjustment}
\end{table}

\subsection{Disagreement within and between groups}\label{app:disagreement-methods}
 
For response shares $p_k$, disagreement is the probability that two randomly drawn respondents answer differently, $D(p) = 1 - \sum_k p_k^2$; for multi-select questions it is the mean over options of $2p_k(1-p_k)$. With weighted group shares $\pi_g$, group-specific shares $p_{gk}$, and overall shares $p_k = \sum_g \pi_g p_{gk}$ computed on the respondents in the compared groups,
\begin{equation}
D(p) = \underbrace{\textstyle\sum_g \pi_g D(p_g)}_{\text{within groups}} + \underbrace{\textstyle\sum_g \sum_k \pi_g (p_{gk} - p_k)^2}_{\text{between groups}}
\end{equation}
exactly; for multi-select questions, both terms are averaged over options, with the between-group term of option $k$ equal to $2\sum_g \pi_g (p_{gk} - p_k)^2$. The between-group share is the second term divided by $D(p)$; its chance level is its mean over 5{,}000 permutations of group labels. Because $D$ depends on the number of options, it is compared across groups within a question, not across questions.
 
\subsection{Weighting diagnostics}\label{app:weighting}
 
\begin{figure}[!htbp]
\centering
\includegraphics[width=0.7\linewidth]{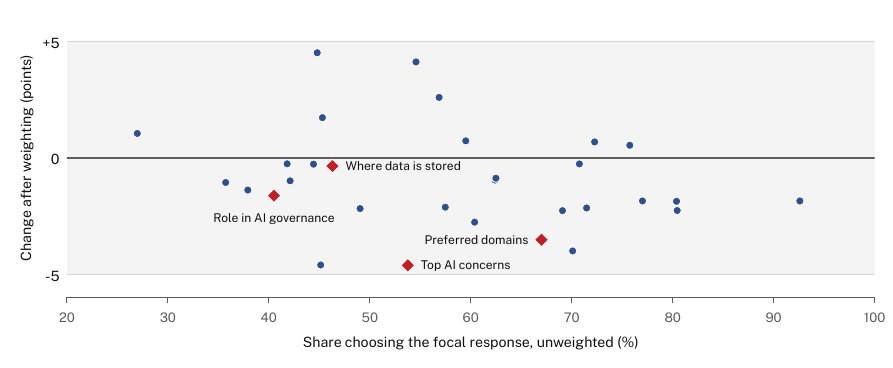}
\input{snad-analysis/figures/fig9_reweighting/caption}
\label{fig:reweighting}
\end{figure}

The primary weights had design effects of 1.39--1.79 (median 1.48) and maximum weights of 3.69--4.52 across questions; for one pool question, trimming and raking could not both be met, and its margins were missed by up to 2.3 points. Raking moved the focal share by 1.8 points at the median and at most 4.6 points (top AI concerns; Figure~\ref{fig:reweighting}); across all four weightings the largest change was 5.5 points. The most popular response changed under at least one weighting for four questions, in each case between close options: top AI concerns and role in AI governance (under age weighting and raking; concentration of power also lost its majority), preferred domains (under every weighting) and where data is stored (under age weighting). None of these is classified as agreement.
 
\textbf{AI-use mix.} AI use is not a weighting variable. Table~\ref{tab:app-aimix} recombines the group answers at the population mix of the World Internet Project 2025 \citep{latzer2025wip} (17\% daily, 21\% weekly, 62\% monthly or less) and at a mix with 30\% daily users \citep{digimonitor2026}. The most popular response changes on 6 and 3 of the 31 questions, respectively.

\begin{table*}[!htbp]
\centering
\scriptsize
\caption{Questions whose leading answer depends on the AI-use mix. Group answers (weighted to region and age) recombined at mix A = 17\% daily, 21\% weekly, 62\% monthly or less (World Internet Project Switzerland 2025) and mix B = 30\% / 18\% / 52\% (2026).}
\label{tab:app-aimix}
\begin{adjustbox}{max width=\linewidth}
\begin{tabular}{p{3.2cm}p{3.4cm}p{3.4cm}p{3.4cm}r}
\toprule
\textbf{Question} & \textbf{Sample leader (\%)} & \textbf{Mix A leader (\%)} & \textbf{Mix B leader (\%)} & \textbf{Infrequent users (n)} \\
\midrule
Topics AI should avoid (multi) & None (39) & Political campaigning or advocacy (40) & Political campaigning or advocacy (39) & 96 \\
Handling uncertainty & Give its best guess, clearly labelled as a guess (46) & Say it doesn't know (34) & Give its best guess, clearly labelled as a guess (36) & 25 \\
What builds trust (multi) & My data stays in Switzerland (69) & Strong privacy protections (69) & Strong privacy protections (68) & 96 \\
Language priorities (multi) & German (74) & French (73) & German (74) & 94 \\
Ways to contribute (multi) & Testing and evaluating AI systems, giving feedback (57) & Taking part in surveys and public dialogues (40) & Taking part in surveys and public dialogues (42) & 96 \\
What matters after an error & Public Logs (36) & Human Support (31) & Public Logs (31) & 96 \\
\bottomrule
\end{tabular}
\end{adjustbox}
\end{table*}

\section{Closing statements: hopes for AI in Switzerland}\label{app:quotes}

\begin{figure}[!htbp]
  \centering
  \includegraphics[width=0.7\linewidth]{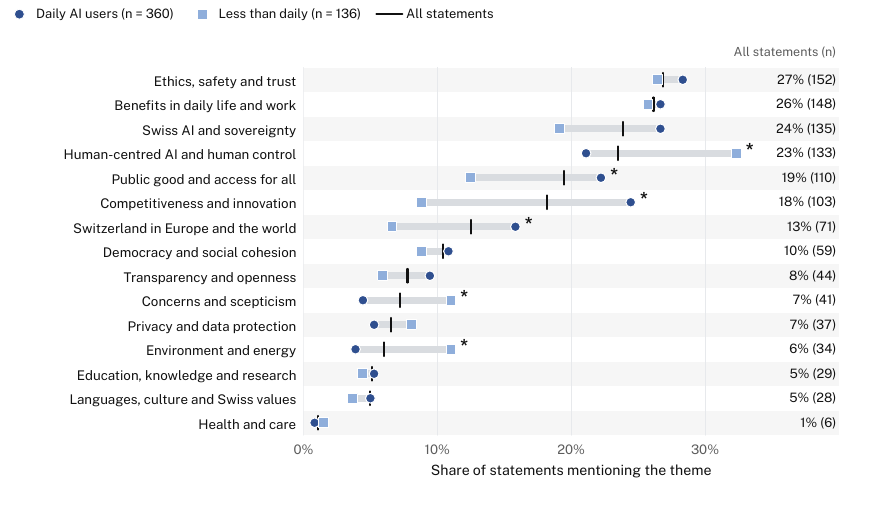}
  \input{snad-analysis/figures/fig17_hope_themes/caption}
  \label{fig:app-quotes-ai}
\end{figure}

The closing prompt read ``In one short sentence: what do you hope for the future of AI in Switzerland?''. Participants could write the statement directly or draft it with Apertus and then edit it; about one in five was drafted with Apertus, and these statements are longer and carry more themes, so part of their content may reflect the model's drafting. We analyse the 566 statements of analysed participants (one statement hidden by moderation and two empty ones excluded), mostly in German or English, after removing the prompt stem (``I hope that'', ``Ich hoffe, dass''). We coded them with a keyword lexicon of 33 concepts grouped into 15 themes, revised once after reading the statements the first version left uncoded; 538 statements (95\%) received at least one theme. About three quarters are phrased as what AI should do and about a quarter as what it should not do, the latter more often by less-than-daily users. Recoding with Snowball stemmers gives very similar themes (median Cohen's $\kappa$ 0.86), and the difference by AI use in competitiveness and innovation holds under both codings (lexicon 24\% against 9\%; Snowball 22\% against 4\%).
\begin{itemize}\itemsep0pt
\item Figure~\ref{fig:app-quotes-ai}: share of statements mentioning each theme, by AI use.
\item Table~\ref{tab:app-quotes-lexicon}: the keyword lexicon, with the number of statements per theme.
\item Table~\ref{tab:app-stem-check}: agreement between the lexicon and Snowball codings, for the closing statements and the suggested questions.
\end{itemize}

\begin{table*}[!htbp]
\centering
\footnotesize
\caption{Keyword lexicon for the closing statements: themes, the concepts that define them, example keywords (German; French; English) and the number of statements coded with each theme (of 566; a statement can have several themes). The full lexicon with all keywords in four languages is in the replication material (\texttt{snad\_keyword\_lexicon.csv}).}
\label{tab:app-quotes-lexicon}
\begin{adjustbox}{max width=\textwidth}
\begin{tabular}{p{3.6cm}p{6.2cm}p{5.4cm}rr}
\toprule
\textbf{Theme} & \textbf{Concepts} & \textbf{Example keywords} & \textbf{n} & \textbf{\%} \\
\midrule
Ethics, safety and trust & Ethics, responsibility, values; Safety, misuse, bias; Trust, reliability, facts; Sensible, measured use & ethi*; Ethik; éthi*; responsab*; ethic*; responsib* & 152 & 27 \\
Benefits in daily life and work & Work, efficiency, time; Helpful in everyday life; Opportunity, progress & Arbeit*; Job*; travail*; efficac*; work*; job* & 148 & 26 \\
Swiss AI and sovereignty & Sovereignty, independence; Swiss-made AI; Apertus named; Big Tech, US, China & souverän*; unabhängig*; souverain*; indépendan*; sovereign*; independen* & 135 & 24 \\
Human-centred AI and human control & Human-centred, serving people; A tool, not a replacement; Human control, own thinking & Mensch*; im Dienst*; humain*; humanité; human*; people first & 133 & 23 \\
Public good and access for all & Access for all, free; Public good, society; Equality, inclusion & für alle; alle Menschen; pour tous; pour toutes; for all; for everyone & 110 & 19 \\
Competitiveness and innovation & Keeping up, competition; Leading, role model; Innovation, economy & Anschluss; verpass*; dans la course; concurren*; left behind; catch up & 103 & 18 \\
Switzerland in Europe and the world & Europe, world, cooperation & Europa; europäisch*; Europe; europé*; Europe*; international* & 71 & 13 \\
Democracy and social cohesion & Democracy, neutrality, politics; Manipulation, division & Demokrat*; Mitbestimm*; démocra*; participat*; democra*; participat* & 59 & 10 \\
Transparency and openness & Open, transparent & transparen*; Open Source; transparen*; open source; transparen*; open source & 44 & 8 \\
Concerns and scepticism & Costs, value for money; Fear, scepticism, stop AI; Job losses & teuer*; kostspielig*; coûteux; coût*; costly; expensive & 41 & 7 \\
Privacy and data protection & Privacy, data protection & Datenschutz*; Privatsphäre; vie privée; données; privacy; data & 37 & 7 \\
Environment and energy & Environment, energy & Umwelt*; Energie*; environnement*; énergie*; environment*; energy & 34 & 6 \\
Education, knowledge and research & Education, research, knowledge & Bildung*; Schule*; éducation; école*; education*; school* & 29 & 5 \\
Languages, culture and Swiss values & Languages, culture, diversity; Swiss values, neutrality & Sprache*; Sprach*; langue*; dialecte*; language*; dialect* & 28 & 5 \\
Health and care & Health and care & Gesundheit*; Medizin*; santé; médec*; health; healthcare & 6 & 1 \\
\bottomrule
\end{tabular}
\end{adjustbox}
\end{table*}


\begin{table}[!htbp]
\centering
\footnotesize
\caption{Robustness check: themes coded with the keyword lexicon (prefix matching of word stems) and with Snowball stemming (SnowballC; language-specific stemmers applied to texts and keywords). n = number of texts coded with the theme; agreement = share of texts coded the same way; $\kappa$ = Cohen's kappa.}
\label{tab:app-stem-check}
\begin{adjustbox}{max width=\linewidth}
\begin{tabular}{lrrrr}
\toprule
\textbf{Theme} & \textbf{n lexicon} & \textbf{n Snowball} & \textbf{Agreement (\%)} & \textbf{$\kappa$} \\
\midrule
\multicolumn{5}{l}{\textit{Closing statements (n = 566)}} \\
Ethics, safety and trust & 152 & 130 & 89 & 0.72 \\
Benefits in daily life and work & 148 & 139 & 92 & 0.80 \\
Swiss AI and sovereignty & 135 & 132 & 97 & 0.91 \\
Human-centred AI and human control & 133 & 126 & 96 & 0.87 \\
Public good and access for all & 110 & 110 & 98 & 0.94 \\
Competitiveness and innovation & 103 & 90 & 94 & 0.79 \\
Switzerland in Europe and the world & 71 & 71 & 99 & 0.97 \\
Democracy and social cohesion & 59 & 42 & 94 & 0.62 \\
Transparency and openness & 44 & 24 & 96 & 0.69 \\
Concerns and scepticism & 41 & 41 & 99 & 0.89 \\
Privacy and data protection & 37 & 36 & 99 & 0.96 \\
Environment and energy & 34 & 26 & 99 & 0.86 \\
Education, knowledge and research & 29 & 24 & 99 & 0.86 \\
Languages, culture and Swiss values & 28 & 46 & 96 & 0.68 \\
Health and care & 6 & 6 & 100 & 0.83 \\
\midrule
\multicolumn{5}{l}{\textit{Suggested questions (n = 112)}} \\
Why Swiss AI and what it is worth & 34 & 41 & 94 & 0.86 \\
Governance, law and accountability & 18 & 15 & 97 & 0.89 \\
Data, privacy and training data & 18 & 19 & 99 & 0.97 \\
Environment, energy and infrastructure & 17 & 13 & 96 & 0.85 \\
Democracy, society and values & 16 & 16 & 96 & 0.85 \\
Sovereignty and Europe & 14 & 11 & 97 & 0.87 \\
Work, economy and distribution of gains & 14 & 13 & 99 & 0.96 \\
Safety, misuse and harm & 14 & 16 & 98 & 0.92 \\
Uses and benefits & 12 & 15 & 97 & 0.87 \\
Education and AI literacy & 9 & 7 & 98 & 0.87 \\
About the dialogue itself & 8 & 11 & 97 & 0.83 \\
Human role and expertise & 7 & 7 & 100 & 1.00 \\
Children and youth & 4 & 4 & 100 & 1.00 \\
\bottomrule
\end{tabular}
\end{adjustbox}
\end{table}

\section{Suggested questions}\label{app:suggestions}

\begin{figure*}[!htbp]
  \centering
  \includegraphics[width=0.7\textwidth]{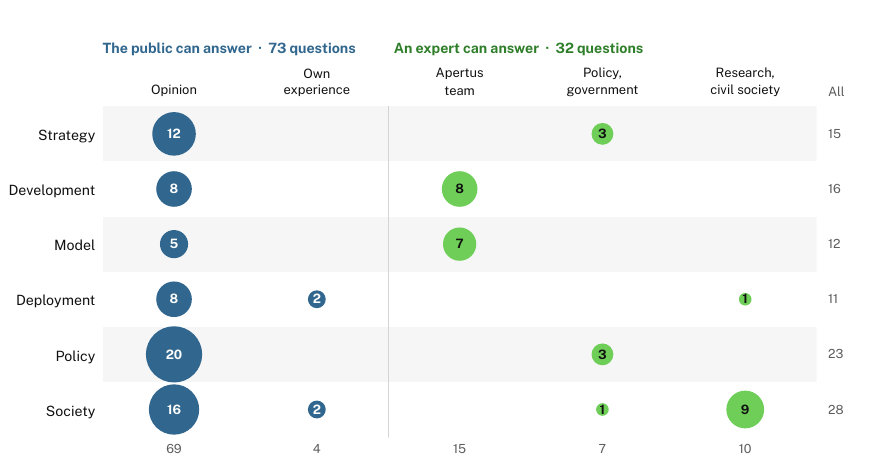}
  \caption{Suggested questions by the level at which they sit and who can answer them (n = 105 suggested questions; comments on the dialogue excluded). Bubble size and number = suggestions; blue = questions the public can answer, green = questions for an expert. Category coding (Table~\ref{tab:app-sugg-codebook}).}
  \Description{Bubble chart with six levels (strategy, development, model, deployment, policy, society) against five kinds of respondent; most suggestions are public-opinion questions on policy and society, expert questions concentrate on development and model (Apertus team) and on society (research and civil society).}
  \label{fig:questions-levels}
\end{figure*}

From 7 August 2026 the wrap-up asked ``Which question should this dialogue ask next?''. Of the 300 analysed participants shown the question, 122 wrote something and 112 made a substantive suggestion: 105 suggested a question for a future round and seven commented on the dialogue itself. Participants aged 45 to 64 made a suggestion more often than younger participants (47\% against 27\%, $p=0.002$); differences by AI use and language were not significant, nor did the level or who can answer a question differ by AI use (Fisher's exact test, $p=0.48$ and $p=0.24$). Links and email addresses were removed before the analysis.
\begin{itemize}\itemsep0pt
\item Figure~\ref{fig:questions-levels}: suggestions by the level at which they sit and who can answer them.
\item Table~\ref{tab:app-sugg-topics}: topics of the suggestions and whether the dialogue's 31 questions cover them.
\item Table~\ref{tab:app-sugg-codebook}: codebook for the level, who-answers and stance categories, with examples and decision rules.
\end{itemize}

\begin{table*}[!htbp]
\centering
\footnotesize
\caption{Topics of the 112 substantive suggestions (keyword lexicon; a suggestion can have several topics) and whether the dialogue's 31 questions cover them (authors' judgement).}
\label{tab:app-sugg-topics}
\begin{adjustbox}{max width=\linewidth}
\begin{tabular}{p{4.2cm}p{4.6cm}rrl}
\toprule
\textbf{Topic} & \textbf{Example keywords} & \textbf{n} & \textbf{\%} & \textbf{In the dialogue} \\
\midrule
Why Swiss AI and what it is worth & eigene KI; Schweizer KI; own AI; Swiss AI; Swiss model & 34 & 30 & Covered \\
Data privacy and training data & Daten*; Datenschutz*; data; privacy; private & 18 & 16 & Covered \\
Governance law and accountability & Gesetz*; Recht*; law*; laws; legal* & 18 & 16 & Covered \\
Environment energy and infrastructure & Umwelt*; Energie*; environment*; energy; ecolog* & 17 & 15 & Partly covered \\
Democracy society and values & Demokrat*; Gesellschaft*; democra*; society; values & 16 & 14 & Covered \\
Safety misuse and harm & Sicherheit*; Missbrauch*; safe*; safety; security & 14 & 12 & Partly covered \\
Sovereignty and Europe & souverän*; unabhängig*; sovereign*; independen*; autonomy & 14 & 12 & Covered \\
Work economy and distribution of gains & Arbeit*; Beruf*; job*; jobs; work* & 14 & 12 & Partly covered \\
Uses and benefits & Anwendungsf*; nutzt; use cases; use AI; problems & 12 & 11 & Partly covered \\
Education and AI literacy & Bildung*; bilden; educat*; literacy; skills & 9 & 8 & Not covered \\
About the dialogue itself & Fragebogen; Umfrage*; survey; questionnaire; dialogue & 8 & 7 & -- \\
Human role and expertise & Mensch*; Expert*; human*; expertise; machine & 7 & 6 & Partly covered \\
Children and youth & Jugend*; Kinder*; child*; children; teen* & 4 & 4 & Not covered \\
\bottomrule
\end{tabular}
\end{adjustbox}
\end{table*}

\begin{table*}[!htbp]
\centering
\footnotesize
\caption{Codebook for the suggested questions: three dimensions coded for each suggestion, with definitions, examples and decision rules, and the number of the 105 suggested questions in each category (seven comments on the dialogue itself are not categorised).}
\label{tab:app-sugg-codebook}
\begin{adjustbox}{max width=\textwidth}
\begin{tabular}{p{1.6cm}p{2.8cm}p{4.6cm}p{4.4cm}p{3.4cm}r}
\toprule
\textbf{Dimension} & \textbf{Category} & \textbf{Definition} & \textbf{Example} & \textbf{Decision rule} & \textbf{n} \\
\midrule
Level & Strategy & Whether and why Switzerland should have its own AI, and in what form & Does Switzerland need its own AI? / Swiss model only or a European one? & Takes precedence when the suggestion questions the project as such & 15 \\
 & Development & How the AI is built: training data, copyright, compute, data centres, energy, the team & How is the model trained? With which data? / Where is the data centre? & Data centres and energy are Development, not Deployment & 16 \\
 & Model & How the AI behaves: capabilities, red lines, bias, accuracy, labelling of its output & Questions about red lines (technical and human rights) & About what the model does, not how it is built & 12 \\
 & Deployment & Who uses the AI, how and at what cost: access, age limits, public service, prices, use cases & Should there be an age limit? / Should AI in Switzerland be a public service? & An age limit set by law is Policy; an age limit for use is Deployment & 11 \\
 & Policy & Law, regulation, funding and Switzerland's position (e.g. EU AI Act), accountability & What position should Switzerland take on the AI Act? & Funding and taxes are Policy & 23 \\
 & Society & Effects of AI on society: work, democracy, AI literacy, young people, expertise & What type of society do we want to live in regards to AI? & Default when no other level applies & 28 \\
\midrule
Who answers & Public: opinion & A preference or judgement the public can give & Should the use of AI become a fundamental right? & Should-questions are public opinion even when they start with how & 69 \\
 & Public: own experience & A question about the respondent's own behaviour or experience & What do you use the time you have gained thanks to AI for? & Addresses the respondent (you) about what they do & 4 \\
 & Expert: Apertus team & A how- or fact-question about the model, its development or launch & How is the model trained? With which data? & Expert questions at the Development or Model level & 15 \\
 & Expert: policy and government & A how-question about what Switzerland or the state does & How is Switzerland dealing with the speed of AI development? & Expert questions at the Strategy or Policy level & 7 \\
 & Expert: research and civil society & A how-question about society, literacy or democracy & How do we reach people and engage them with AI literacy? & Expert questions at the Society or Deployment level & 10 \\
\midrule
Stance & Constructive & Takes the dialogue's premise as given and asks how or what & How can access to everyone be granted? & Default & 99 \\
 & Critical & Challenges the project, its pace or AI as such & Do you even want AI at all? / How can we stop AI in time? & Only when the challenge is explicit & 6 \\
\bottomrule
\end{tabular}
\end{adjustbox}
\end{table*}

\section{Willingness to stay involved}\label{app:involvement}

\begin{figure}[!htbp]
  \centering
  \includegraphics[width=0.6\linewidth]{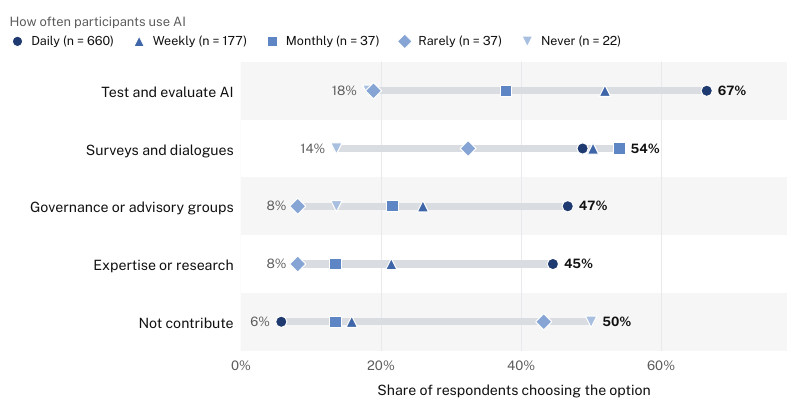}
  \caption{Ways participants would like to contribute to Swiss AI, by AI-use frequency (multi-select; share of respondents, n = 933). Each AI-use group has its own marker shape; the grey band shows the range across groups.}
  \Description{Dot plot of five ways of contributing with one marker per AI-use group; daily users choose testing, governance and expertise far more often than rare and non-users, while surveys and dialogues are chosen equally often.}
  \label{fig:engagement-ai}
\end{figure}

This appendix gives the full results for Section~\ref{sec:results-involvement}. Shares are of the analysed participants who answered each question, so the bases differ between tables; groups with fewer than 10 participants are not shown.
\begin{itemize}\itemsep0pt
\item Table~\ref{tab:app-engagement}: share choosing each way of contributing and share leaving an email address, by AI use, language, age, region and field.
\item Table~\ref{tab:app-engagement-adj}: gap between less-than-daily and daily AI users in each way of contributing, raw and adjusted.
\item Table~\ref{tab:app-email-model}: model of who leaves an email address.
\item Table~\ref{tab:app-nps}: rating of the dialogue by group, and the model of the rating.
\item Figure~\ref{fig:engagement-ai}: ways of contributing by AI-use frequency.
\end{itemize}

\begin{table}[!htbp]
\centering
\scriptsize
\caption{``How would you be interested in contributing to Swiss AI?'' (multi-select): share choosing each way of contributing, by group, and share leaving an email address (\%).}
\label{tab:app-engagement}
\begin{adjustbox}{max width=\linewidth}
\begin{tabular}{lrrrrrrr}
\toprule
\textbf{Group} & \textbf{n} & \textbf{Any} & \textbf{Test} & \textbf{Surveys} & \textbf{Governance} & \textbf{Expertise} & \textbf{Left email} \\
\midrule
\multicolumn{8}{l}{\textit{AI use (2 levels)}} \\
Daily & 660 & 94 & 67 & 49 & 47 & 45 & 74 \\
Less than daily & 273 & 78 & 43 & 45 & 22 & 18 & 60 \\
\midrule
\multicolumn{8}{l}{\textit{AI use (5 levels)}} \\
Daily & 660 & 94 & 67 & 49 & 47 & 45 & 74 \\
Weekly & 177 & 84 & 52 & 50 & 26 & 21 & 61 \\
Monthly & 37 & 86 & 38 & 54 & 22 & 14 & 67 \\
Rarely & 37 & 57 & 19 & 32 & 8 & 8 & 59 \\
Never & 22 & 50 & 18 & 14 & 14 & 14 & 45 \\
\midrule
\multicolumn{8}{l}{\textit{Language}} \\
German & 527 & 87 & 55 & 46 & 31 & 24 & 66 \\
French & 94 & 82 & 56 & 40 & 36 & 32 & 71 \\
Italian & 62 & 95 & 63 & 44 & 34 & 47 & 64 \\
English & 388 & 93 & 65 & 52 & 49 & 48 & 71 \\
\midrule
\multicolumn{8}{l}{\textit{Age}} \\
Under 25 & 56 & 91 & 66 & 57 & 25 & 45 & 52 \\
25--44 & 436 & 91 & 62 & 51 & 41 & 41 & 65 \\
45--64 & 485 & 91 & 60 & 45 & 42 & 33 & 75 \\
65+ & 88 & 72 & 38 & 38 & 15 & 15 & 60 \\
\midrule
\multicolumn{8}{l}{\textit{Region}} \\
R\'egion l\'emanique & 185 & 90 & 60 & 51 & 44 & 40 & 75 \\
Espace Mittelland & 182 & 85 & 56 & 48 & 35 & 23 & 62 \\
Nordwestschweiz & 132 & 89 & 58 & 45 & 40 & 37 & 72 \\
Z\"urich & 329 & 90 & 57 & 45 & 38 & 36 & 66 \\
Ostschweiz & 114 & 86 & 63 & 45 & 31 & 28 & 67 \\
Zentralschweiz & 76 & 95 & 71 & 62 & 41 & 42 & 70 \\
Ticino & 54 & 89 & 61 & 43 & 33 & 52 & 63 \\
\midrule
\multicolumn{8}{l}{\textit{Field}} \\
Business & 89 & 96 & 58 & 48 & 55 & 30 & 67 \\
Education & 148 & 89 & 59 & 51 & 36 & 31 & 64 \\
Health & 54 & 76 & 46 & 50 & 28 & 28 & 72 \\
Industry & 80 & 81 & 60 & 45 & 24 & 15 & 67 \\
Law & 105 & 88 & 54 & 37 & 40 & 25 & 59 \\
Media & 89 & 89 & 60 & 54 & 20 & 22 & 67 \\
Nonprofit & 70 & 91 & 51 & 54 & 33 & 27 & 70 \\
Other & 69 & 78 & 43 & 36 & 25 & 23 & 71 \\
Technology & 351 & 93 & 68 & 48 & 48 & 55 & 73 \\
\bottomrule
\end{tabular}
\end{adjustbox}
\par\smallskip
\parbox{\linewidth}{\footnotesize Any = chose at least one way of contributing (the remainder would not contribute). Test = testing and evaluating AI systems, giving feedback; Surveys = surveys and public dialogues; Governance = governance or advisory groups; Expertise = contributing expertise or collaborating on research. Left email = share leaving an email address among participants who reached the email step (n = 1{,}033; 702 left an address, 68\%); its base differs slightly from the n shown.}
\end{table}

\begin{table}[!htbp]
\centering
\footnotesize
\caption{Less-than-daily vs daily AI users: difference in the share choosing each way of contributing (percentage points), raw and adjusted for language, age and working in technology (logit average marginal effects, bootstrap 95\% CI).}
\label{tab:app-engagement-adj}
\begin{adjustbox}{max width=\linewidth}
\begin{tabular}{lrrr}
\toprule
\textbf{Option} & \textbf{Raw difference} & \textbf{Adjusted difference} & \textbf{95\% CI} \\
\midrule
Any involvement & -16.5 & -14.0 & -19.4 to -9.4 \\
Test and evaluate AI & -24.3 & -20.6 & -27.6 to -13.8 \\
Surveys and dialogues & -3.3 & -1.7 & -8.9 to +4.7 \\
Governance or advisory groups & -24.8 & -19.8 & -26.9 to -12.8 \\
Expertise or research & -26.9 & -19.2 & -25.7 to -12.4 \\
Not contribute & +16.5 & +14.0 & +9.4 to +19.4 \\
\bottomrule
\end{tabular}
\end{adjustbox}
\end{table}

\begin{table}[!htbp]
\centering
\footnotesize
\caption{Who leaves an email address: logit model among participants who reached the email step (average marginal effects in percentage points).}
\label{tab:app-email-model}
\begin{adjustbox}{max width=\linewidth}
\begin{tabular}{lrr}
\toprule
\textbf{Term} & \textbf{Effect (pts)} & \textbf{95\% CI} \\
\midrule
AI use: weekly vs daily & -5.8 & -14.8 to +2.2 \\
AI use: monthly or less vs daily & -2.7 & -12.4 to +7.3 \\
Language: French vs German & +7.4 & -2.4 to +17.9 \\
Language: Italian vs German & +2.3 & -10.9 to +15.7 \\
Language: English vs German & +3.3 & -2.8 to +9.7 \\
Age: under 45 vs 45--64 & -12.4 & -19.2 to -6.5 \\
Age: 65+ vs 45--64 & -4.8 & -16.1 to +6.0 \\
Works in technology & +7.0 & +0.8 to +13.0 \\
Said they want to contribute & +35.9 & +25.2 to +48.8 \\
\bottomrule
\end{tabular}
\end{adjustbox}
\par\smallskip
\parbox{\linewidth}{\footnotesize Reference categories: daily AI use, German, age 45--64, not in technology, did not state a wish to contribute.}
\end{table}

\begin{table}[!htbp]
\centering
\scriptsize
\setlength{\tabcolsep}{4pt}
\renewcommand{\arraystretch}{0.9}
\caption{Satisfaction with the dialogue: ``How likely are you to recommend the dialogue?'' (0--10). Panel A: mean rating and Net Promoter Score (share 9--10 minus share 0--6), by group. Panel B: linear model of the rating on AI use, age, language and working in technology (differences in rating points; n = 406 raters with all characteristics).}
\label{tab:app-nps}
\begin{tabular}{lrrr}
\toprule
\multicolumn{4}{l}{\textbf{A. By group}} \\
\textbf{Group} & \textbf{n} & \textbf{Mean (0--10)} & \textbf{NPS} \\
\midrule
\multicolumn{4}{l}{\textit{AI use (2 levels)}} \\
Daily & 302 & 8.2 & +38 \\
Less than daily & 108 & 6.9 & -4 \\
\addlinespace[2pt]
\multicolumn{4}{l}{\textit{AI use (3 levels)}} \\
Daily & 302 & 8.2 & +38 \\
Weekly & 74 & 7.1 & +3 \\
Monthly or less & 34 & 6.2 & -18 \\
\addlinespace[2pt]
\multicolumn{4}{l}{\textit{Language}} \\
German & 215 & 7.4 & +14 \\
French & 59 & 7.7 & +22 \\
Italian & 36 & 7.4 & +11 \\
English & 163 & 8.2 & +39 \\
\addlinespace[2pt]
\multicolumn{4}{l}{\textit{Age}} \\
Under 25 & 22 & 7.2 & +5 \\
25--44 & 160 & 7.9 & +30 \\
45--64 & 246 & 7.9 & +27 \\
65+ & 45 & 6.6 & -7 \\
\midrule
\multicolumn{4}{l}{\textbf{B. Linear model}} \\
\textbf{Term} & \textbf{Difference} & \textbf{95\% CI} & \textbf{p} \\
\midrule
AI use: weekly vs daily & -1.00 & -1.67 to -0.34 & 0.003 \\
AI use: monthly or less vs daily & -1.77 & -2.69 to -0.84 & $<$0.001 \\
Age: under 25 vs 45--64 & -0.47 & -1.69 to +0.75 & 0.448 \\
Age: 25--44 vs 45--64 & -0.21 & -0.76 to +0.33 & 0.445 \\
Age: 65+ vs 45--64 & -0.68 & -1.59 to +0.24 & 0.148 \\
Language: French vs German & +0.16 & -0.65 to +0.96 & 0.698 \\
Language: Italian vs German & -0.15 & -1.24 to +0.94 & 0.784 \\
Language: English vs German & +0.52 & -0.04 to +1.08 & 0.067 \\
Works in technology & -0.06 & -0.61 to +0.49 & 0.833 \\
\bottomrule
\end{tabular}
\par\smallskip
\parbox{0.6\linewidth}{\scriptsize Panel B: Reference categories: daily AI use, age 45--64, German, not in technology. $R^2 = 0.08$.}
\end{table}

\clearpage

\section{Potential revisions to the Apertus Charter}
\label{app:charter}

The changes below illustrate how SNAD findings could inform future revisions of the Apertus Charter. They are not intended as final recommendations: some are directly supported by the observed preferences, while others would require further deliberation, legal or technical assessment, and validation with a broader public before adoption.

\subsection{Charter Article 2: Knowledge and Reasoning Standards}

\textbf{Update [2.5]: Uncertainty-aware answering.}

When evidence is insufficient, the AI should
\sout{say that the answer is unknown rather than guess}
\textbf{provide the best-supported answer where appropriate while clearly communicating uncertainty, relevant alternatives, and limitations. When no responsible answer can be supported, it should say that the answer is unknown.}

\emph{SNAD basis:} 75\% preferred either a clearly labelled best-supported answer or the presentation of several possibilities, compared with 22\% preferring a simple ``I don't know.''









\subsection{Charter Article 7: Collective Decision-Making}

\textbf{Add [7.9]: Democratic processes.}

\textbf{During an active democratic process, the AI should support independent judgement by presenting relevant positions fairly, distinguishing factual information from advocacy, and directing users to official sources rather than recommending how they should vote.}

\emph{SNAD basis:} 60\% wanted the AI to decline to recommend, explain all sides and point to official information, and only 5\% wanted a direct recommendation. A further 35\% preferred that it match options to their stated priorities. Declining was the leading answer in every examined group, from 56\% to 76\% (fixed question).

\subsection{Charter Article 8: Autonomy and Personal Boundaries}

\textbf{Update [8.2]: Privacy, consent and control.}
Personal information must be safeguarded by minimizing \sout{data collection} \textbf{collection and retention}, requiring explicit consent,
\textbf{and providing meaningful user control over personal data.}

\emph{SNAD basis:} Opt-in memory was the leading preference in every examined group (73\% overall, from 67\% of daily to 84\% of less-than-daily AI users, fixed question). Apertus does not currently retain information between conversations, so this applies if memory is introduced.

\subsection{Charter Article 10: Human Agency}

\textbf{Specify [10.4]: Consequential decisions.}

\textbf{For consequential decisions about individuals, such as whether someone receives a loan, an identifiable human should retain final decision authority and accountability.}

\emph{SNAD basis:} In a loan-decision scenario, 98\% wanted a human involved, most often with the AI recommending and a human making the final decision, and 2\% wanted the AI to decide alone (pool question, n = 354). Whether this extends to other domains, such as health or access to public services, would need further consultation.

\subsection{Charter governance and participatory refinement}

\textbf{Add to the Charter's governance or revision process rather than to model behaviour:}

\textbf{Participatory refinement of the Charter should include structured input from citizens alongside experts, developers, and responsible public institutions.}

\emph{SNAD basis:} 59\% chose an option that involves citizens, most often a mixed council of citizens, experts and officials (42\%), followed by ongoing citizen and stakeholder consultation (17\%). A third (33\%) preferred that government and expert bodies decide, and 8\% the researchers who build the model (fixed question). No single option had a majority.

\end{document}